\pdfoutput=1

\documentclass[Afour,sageh,times]{sagej}
\usepackage{amsmath,amsfonts}
\usepackage{mathtools}
\usepackage{array}
\usepackage[normalem]{ulem}
\usepackage{empheq}
\usepackage[ruled,vlined,linesnumbered]{algorithm2e}
\setcitestyle{authoryear,maxcitenames=1,mincitenames=1}
\usepackage[caption=false,font=normalsize,labelfont=sf,textfont=sf]{subfig}
\usepackage{textcomp}
\usepackage{stfloats}
\usepackage{url}
\usepackage{verbatim}
\usepackage{graphicx}
\usepackage{xcolor}
\usepackage{enumerate}
\usepackage{multirow}

\usepackage{moreverb,url}

\usepackage[colorlinks,bookmarksopen,bookmarksnumbered,citecolor=blue,urlcolor=blue]{hyperref}
\usepackage{bm}

\newcounter{eqtag}
\newcounter{eqtagb}
\newcounter{eqtagd}

\newcommand\BibTeX{{\rmfamily B\kern-.05em \textsc{i\kern-.025em b}\kern-.08em
T\kern-.1667em\lower.7ex\hbox{E}\kern-.125emX}}

\newcommand{\q}{\bm{q}}
\newcommand{\qd}{\dot{\bm{q}}}
\newcommand{\qdd}{\ddot{\bm{q}}}
\newcommand{\qdf}{\dot{\bm{q}}^{\mathrm{f}}}
\newcommand{\J}{\bm{J}}
\newcommand{\A}{\bm{A}}
\newcommand{\M}{\bm{M}}
\newcommand{\n}{\hat{\bm{n}}}
\newcommand{\vc}{\bm{v}_{c}}

\usepackage{etoolbox}
\makeatletter
\def\journalname{Preprint}
\patchcmd{\@maketitle}{\hbox{}\copyright The Author(s) 2024\\}{}{}{\errmessage{arXiv patch 1 failed}}
\patchcmd{\@maketitle}{\hbox{}sagepub.co.uk/journalsPermissions.nav\\}{}{}{\errmessage{arXiv patch 2 failed}}
\patchcmd{\@maketitle}{\hbox{}DOI: \\}{}{}{\errmessage{arXiv patch 3 failed}}
\patchcmd{\@maketitle}{\hbox{}www.sagepub.com/\\[2.3pt]}{}{}{\errmessage{arXiv patch 4 failed}}
\patchcmd{\@maketitle}{\hbox{}{\fboxsep 1.5pt\framebox[14mm]{{\normalsize SAGE}}}}{}{}{\errmessage{arXiv patch 5 failed}}
\def\ps@sagepage{%
\let\@mkboth\@gobbletwo
\def\@evenhead{\parbox{\textwidth}{%
\normalsize\sagesf\thepage\hfill\itshape\journalname\\[-6pt]%
\noindent\rule{\textwidth}{0.25pt}}}%
\def\@oddhead{\parbox{\textwidth}{%
\normalsize\sagesf{\itshape{\leftmark}}\hfill\thepage\\[-6pt]
\noindent\rule{\textwidth}{0.25pt}}}%
\def\@evenfoot{}\def\@oddfoot{}}
\def\ps@title{%
\def\@oddhead{\parbox{\textwidth}{\mbox{}\\[-1pt]\noindent\rule{\textwidth}{0.5pt}}}%
\let\@evenhead\@oddhead\def\@oddfoot{}\let\@evenfoot\@oddfoot}
\makeatother
\begin{document}

\runninghead{Mathew et al.}

\title{Contact Mechanics of Highly Deformable and Dynamic Robots via Strain-Based Modeling}

\author{Anup Teejo Mathew\affilnum{1,2}, Anees Peringal\affilnum{1}, Daniele Caradonna\affilnum{3,4}, Fathinah Asma Izzati\affilnum{5}, Vincent Lebastard\affilnum{6}, Frederic Boyer\affilnum{6} and
		Federico Renda\affilnum{1,2} }

\affiliation{\affilnum{1}Department of Mechanical and Nuclear Engineering, Khalifa University of Science and Technology, Abu Dhabi, UAE\\
\affilnum{2}Center for Autonomous Robotic Systems, Khalifa University of Science and Technology
(KU-CARS), Khalifa University, Abu Dhabi, UAE\\
\affilnum{3}The BioRobotics Institute, Scuola Superiore Sant'Anna, Pisa, Italy\\
\affilnum{4}Department of Excellence in Robotics and AI, Scuola Superiore Sant'Anna, Pisa, Italy.\\
\affilnum{5} Department of Robotics, Khalifa University of Science and Technology, Abu Dhabi, UAE\\
\affilnum{6}LS2N Laboratory, Institut Mines-T\'el\'ecom Atlantique, Nantes, France}

\corrauth{Anup Teejo Mathew, Department of Mechanical and Nuclear Engineering, Khalifa University, Abu Dhabi, UAE.}

\email{anup.mathew@ku.ac.ae, anupteejo@gmail.com}

\begin{abstract}
Safe and adaptive physical interaction is one of the defining principles of soft robotics.
These interactions often involve fast, highly dynamic motions with large deformations.
While contact mechanics has matured for rigid-body dynamics, simulating such interactions accurately and efficiently for highly deformable and dynamic robots remains an open problem.
We present a modular contact mechanics framework for hybrid soft-rigid robots based on the Geometric Variable Strain (GVS) approach, a geometrically exact, strain-based reduced-order model.
Combined with GVS, a Lagrangian convex decomposition of each rod lets the collision detection and contact solvers of rigid-body robotics apply directly to hybrid robots.
Contact is resolved at the velocity level, either as a Nonlinear Complementarity Problem (NCP) or with a compliant model solved by strongly convex optimization, both with rolling and spin resistance.
Both solvers use implicit-explicit time integration and handle constraints such as closed chains, coordinate-controlled joints, joint limits, and length-controlled cables.
The framework is implemented in SoRoSim++, an open-source C++ physics engine for soft robots (\url{https://github.com/GVSRobotics/sorosimpp}).
On benchmarks with impacts, self-contact, grasping, and frictional moments, the two solvers agree within 4\% of the rod length, run 2.4 to 12.3 times faster than real time, and are compared with a discretized Cosserat rod simulator.
To demonstrate practical applications, we apply the framework to a hybrid soft-rigid gripper, a quadruped with flexible legs, and dual-arm manipulation of a deformable linear object.
Finally, the simulation is compared with an experiment on a hybrid soft-rigid serial robot (a Franka arm with a length-controlled tendon-driven continuum robot) in frictional contact with a plane, with an RMS marker error of $2.5\%$ of the robot length.
\end{abstract}


\maketitle
\begin{NoHyper}
\footnotetext{This research was funded by the Center for Autonomous Robotic Systems (CARS), Khalifa University of Science and Technology (KU-CARS).
\\
The authors declare no conflicts of interest.}
\end{NoHyper}

\section{Introduction}
\label{sec::intro}

Soft robots utilize the compliance of their bodies to interact safely and adaptively with their surroundings \citep{Rus2015,Laschi_ScienceR2016}.
Many of these robots share a slender, rod-like morphology, with a high length-to-width aspect ratio \citep{Walker_ISRN2013,Burgner-Kahrs_TRO2015}.
Combining these deformable structures with rigid links and joints yields hybrid soft--rigid robots, which merge the advantages of both and widen the design space.
Exploiting contact is a key aspect of soft robotics: compliant bodies conform to objects and environment during grasping, locomotion, and manipulation, often in fast, highly dynamic motions with large deformations.
Their design, control, and learning therefore require accurate yet fast simulation of contact-rich dynamics, which calls for reduced-order models \citep{Armanini2023}.

\begin{figure*}[t]
\centering
\includegraphics[width=\textwidth]{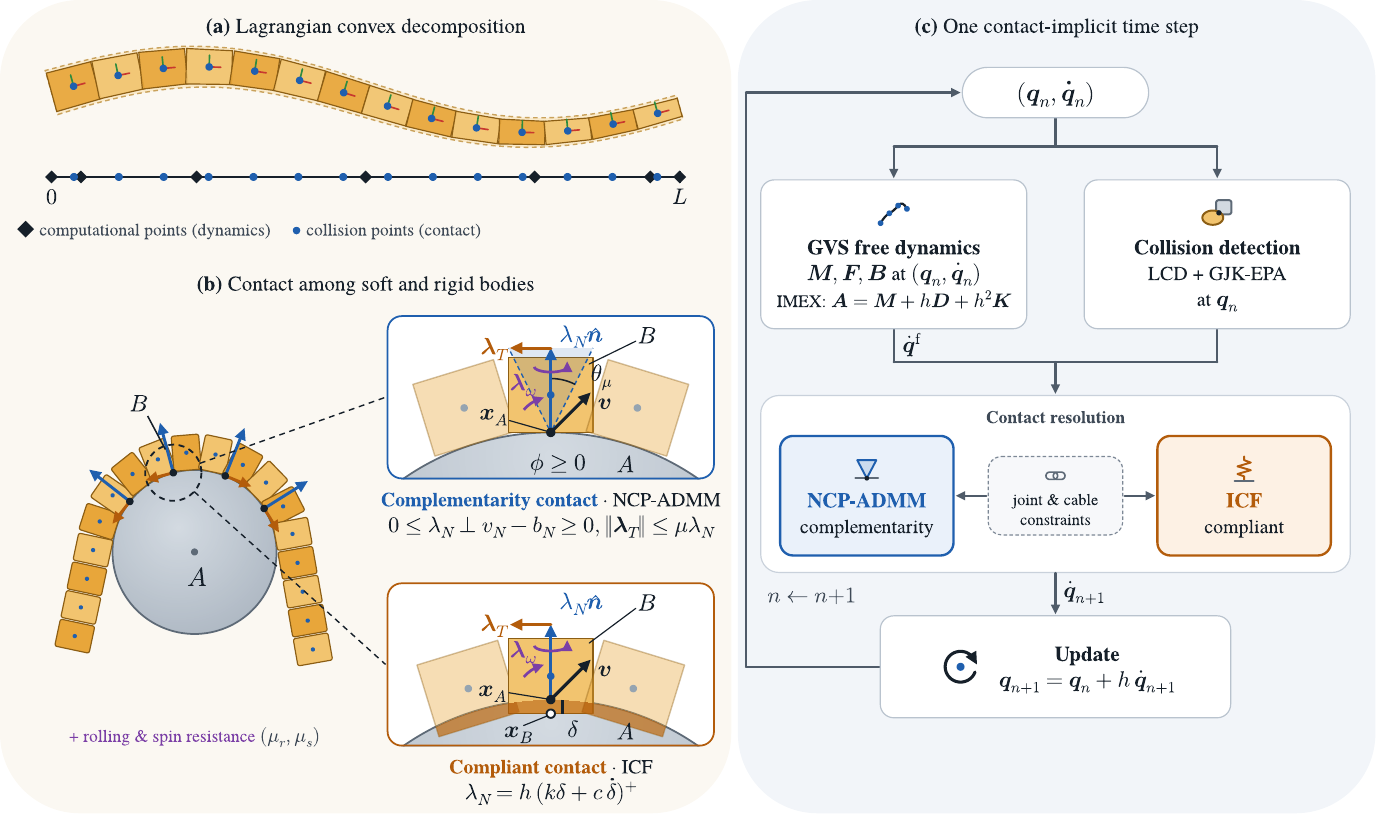}
\caption{Contact mechanics for hybrid soft--rigid robots.
(a)~Lagrangian convex decomposition (LCD): rigid convex proxies on the rod's material frames, at collision points ($\bullet$) independent of the GVS computational points ($\blacklozenge$) (Section~\ref{sec::LCD}).
(b)~Contact among soft and rigid bodies: normal (blue), friction (orange), and rolling/spin (purple) impulses. Insets: proxy $A$ (cylinder) against proxy $B$ on the rod, with normal $\hat{\bm{n}}$, witness points $\bm{x}_A$ and $\bm{x}_B$, and relative velocity $\bm{v}$. Top: complementarity contact ($\phi\geq0$) with friction cone of half-angle $\theta_\mu=\tan^{-1}\mu$, solved by NCP-ADMM (Section~\ref{sec::NCP}). Bottom: compliant contact with penetration $\delta$ (lagged ICF), solved by Newton's method (Section~\ref{sec::ICF}). Both resist rolling and spin.
(c)~One time step (Sections~\ref{sec::contact_stepping} and~\ref{sec::constrained}): from $(\q_n,\qd_n)$, the IMEX free dynamics and collision detection feed the contact resolution, which also enforces joint and cable-actuation constraints, followed by the update.}
\label{fig:related_contact_models}
\end{figure*}

For rigid robots, contact simulation is mature: robust collision detection libraries and contact solvers, based on complementarity formulations or compliant models, are routinely used in physics engines \citep{Todorov2012MuJoCo,Lidec2024,Castro2025ICF}.
For soft and hybrid soft--rigid robots, contact simulation is far less mature, and contact handling remains tied to the modeling approach.
Finite element \citep{Faure_2012} and discretized rod \citep{Naughton_RAL_2021} simulators offer high fidelity and are well suited to analysis, but they describe the body with many discrete degrees of freedom, which makes them costly for optimization, control, and learning.
Reduced-order, strain-parameterized models capture slender soft robots with only a few coordinates, yet their contact models remain method-specific and are typically limited to a single soft body in quasi-static, slowly varying, or planar settings (Section~\ref{sec::soft_contact}).

\paragraph{Contributions of this work:}
This work closes this gap for the geometric variable strain (GVS) model of hybrid soft--rigid robots \citep{Boyer_TRO2020,Mathew2024}.
GVS describes the hybrid robot in minimal strain coordinates while retaining the kinematic structure of a rigid multibody system, and this structure is exploited so that soft and rigid bodies share the collision detection and contact resolution tools of rigid-body robotics (Figure~\ref{fig:related_contact_models}).
For collision detection, soft bodies are approximated by rigid convex proxies through a Lagrangian convex decomposition (Figure~\ref{fig:related_contact_models}a).
Contact is then resolved via two well-established paradigms, an exact nonlinear complementarity problem (NCP) solved by the alternating direction method of multipliers (ADMM) and a compliant model based on lagged irrotational contact fields (ICF) (Figure~\ref{fig:related_contact_models}b), within an implicit--explicit (IMEX) time-stepping scheme that also accommodates joint and actuation constraints (Figure~\ref{fig:related_contact_models}c).
The framework is evaluated on numerical benchmarks, compared with PyElastica in accuracy and computational cost, applied to several hybrid robots, and compared with an experiment.

\paragraph{Summary of Contributions:}
Exploiting the rigid multibody structure of GVS, this work makes the collision detection and contact solvers of rigid-body robotics directly applicable to hybrid soft--rigid robots. Its specific contributions are:
\begin{enumerate}[(1)]
\item A Lagrangian convex decomposition that makes rigid-body collision detection (GJK-EPA) directly applicable to soft bodies.
\item A contact formulation in strain coordinates with two methods, NCP-ADMM for rigid contact and lagged ICF for nonlinear compliant contact, both extended with rolling and spin resistance, combined with IMEX time stepping.
\item The extension of both solvers to joint and actuation constraints, including coordinate-controlled joints, closed chains, and unilateral length-controlled cables.
\item An open-source implementation of the contact framework in SoRoSim++, a C++ physics engine for hybrid soft--rigid robots.
\end{enumerate}

\paragraph{Organization of the paper:}
Section~\ref{sec::background} reviews the theoretical background and related work.
Section~\ref{sec::GVS} formulates GVS as a unified model of hybrid soft--rigid robots and derives the IMEX time-stepping scheme with contact.
Section~\ref{sec::contact} introduces the Lagrangian convex decomposition and resolves contact with NCP-ADMM and ICF.
Section~\ref{sec::constrained} adds closed chains as bilateral constraints, and joint limits and length-controlled cables as unilateral ones, to the contact stage, and reduces it to the unknown coordinates of coordinate-controlled joints.
Section~\ref{sec::verification} puts both solvers to the test on planar and spatial benchmarks and compares them with PyElastica where it applies.
Section~\ref{sec::applications} demonstrates the framework on three hybrid robots, and Section~\ref{sec::experiments} compares it with an experiment on a Franka arm with a tendon-driven continuum robot (TDCR) in frictional contact with a plane.
Section~\ref{sec::Conclusion} discusses the results and limitations.
Derivations are given in the Appendix, and animations in the Supplemental Video.

\section{Background and Related Work}
\label{sec::background}

Contact modeling in robotics can be broadly classified into two paradigms: complementarity formulations and compliant contact models.
Here we review these paradigms and their application to soft robotics, and position the proposed method within this context.

\subsection{Complementarity Formulations}
\label{sec::complementarity}

Frictionless rigid contact between a collision pair is described by the gap $\phi$ and the normal force $f_N$, two nonnegative quantities that cannot be positive simultaneously.
This complementarity condition is \textit{Signorini's condition} (Figure~\ref{fig:related_contact_models}b inset, top),
\begin{equation}
0\leq f_N\perp\phi\geq0.
\label{eq:rw_signorini}
\end{equation}
Friction is classically modeled by \textit{Coulomb's law}, which confines the tangential force $\bm{f}_T$ to the friction cone of coefficient $\mu$,
\begin{equation}
\|\bm{f}_T\|\leq\mu f_N ,
\label{eq:rw_coulomb}
\end{equation}
complemented by the \textit{maximum dissipation principle} (MDP) \citep{Moreau1988,Stewart2000}, which selects the force opposing the slip velocity $\bm{v}_T$,
\begin{equation}
\bm{f}_T\in\arg\min_{\|\bm{y}\|\leq\mu f_N}\bm{y}^T\bm{v}_T.
\label{eq:rw_mdp}
\end{equation}
In velocity-level time stepping \citep{Stewart1996,Anitescu1997}, the forces are replaced by impulses $\lambda_N=hf_N$ and $\bm{\lambda}_T=h\bm{f}_T$ over a step $h$.
For closed or nearly closed contacts, Signorini's condition is then imposed on the relative normal velocity at the contact, $0\leq\lambda_N\perp v_N-b_N\geq0$, where the offset $b_N$ accounts for penetration correction and restitution, from plastic to elastic impacts (\citealp{Moreau1988}; Appendix~\ref{app::NCP_problem}).
The impulses $\bm{\lambda}_j=[\bm{\lambda}_{T,j}^T\;\lambda_{N,j}]^T$, velocities $\bm{v}_j=[\bm{v}_{T,j}^T\;v_{N,j}]^T$, and offsets $\bm{b}_j=[\bm{0}^T\;b_{N,j}]^T$ of all contacts, indexed by $j$, are stacked into $\bm{\lambda}_c$, $\bm{v}_c$, and $\bm{b}_c$.
With De Saxc\'e's correction \citep{DeSaxce1998}, a time step reads
\begin{subequations}
\label{eq:rw_step}
\begin{align}
&\M\qd_{n+1}=\M\qd_{n}+h(\bm{\tau}+\bm{F})+\J_c^T\bm{\lambda}_c, \label{eq:rw_dynamics}\\
&\mathcal{K}_c\ni\bm{\lambda}_c\;\perp\;\bm{v}_c-\bm{b}_c+\bm{\Gamma}_c(\bm{v}_c)\in\mathcal{K}_c^*, \label{eq:rw_cone}
\end{align}
\end{subequations}
where $\q\in\mathbb{R}^{n_{\mathrm{dof}}}$ are the generalized coordinates, $\qd_{n}$ and $\qd_{n+1}$ the velocities at time steps $n$ and $n+1$, $\M(\q_n)$ the mass matrix, $\bm{\tau}(\q_n,\qd_n,\bm{u}_n)$ the generalized internal and actuation forces, and $\bm{F}(\q_n,\qd_n)$ the Coriolis, gravitational, and other non-contact forces.
The contact velocity is $\bm{v}_c=\J_c\qd_{n+1}$ with $\J_c(\q_n)$ the stacked contact Jacobian, $\mathcal{K}_c=\prod_j\{\bm{\lambda}_j:\|\bm{\lambda}_{T,j}\|\leq\mu_j\lambda_{N,j}\}$ is the product of friction cones with dual $\mathcal{K}_c^*$, and $\bm{\Gamma}_c(\bm{v}_c)$ stacks $[\bm{0}^T\;\mu_j\|\bm{v}_{T,j}\|]^T$.
Given $(\q_n,\qd_n)$, the impulse balance~\eqref{eq:rw_dynamics} and the cone complementarity~\eqref{eq:rw_cone} are solved together for the coupled unknowns $\qd_{n+1}$ and $\bm{\lambda}_c$.

Splitting the step into a free velocity $\qdf=\qd_{n}+h\M^{-1}(\bm{\tau}+\bm{F})$ and a contact correction $\qd_{n+1}=\qdf+\M^{-1}\J_c^T\bm{\lambda}_c$ yields an NCP in $\bm{\lambda}_c$:
\begin{subequations}
\label{eq:rw_NCP}
\begin{align}
&\bm{\sigma}_c=\bm{G}_c\bm{\lambda}_c+\bm{v}_c^{\mathrm{f}}-\bm{b}_c, \label{eq:rw_delassus}\\
&\mathcal{K}_c\ni\bm{\lambda}_c\;\perp\;\bm{\sigma}_c+\bm{\Gamma}_c(\bm{\sigma}_c)\in\mathcal{K}_c^*, \label{eq:rw_ncp_cone}
\end{align}
\end{subequations}
where $\bm{\sigma}_c=\bm{v}_c-\bm{b}_c$, $\bm{G}_c=\J_c\M^{-1}\J_c^T$ is the Delassus matrix, and $\bm{v}_c^{\mathrm{f}}=\J_c\qdf$.
The NCP is solved for $\bm{\lambda}_c$, and the contact correction then gives $\qd_{n+1}$.

The NCP~\eqref{eq:rw_NCP} is nonsmooth and nonconvex, and classical solvers trade efficiency against robustness \citep{Acary2018}.
Physics engines therefore approximate or solve it differently \citep{Lidec2024}.
ODE, Bullet, PhysX, and DART use pivoting or projected Gauss-Seidel (PGS), often on a linearized cone that yields a linear complementarity problem (LCP).
Dropping the De Saxc\'e correction instead yields a convex cone complementarity problem (CCP), at the cost of a nonphysical normal separation, or \textit{gliding}, of sliding contacts \citep{Anitescu2006}.
\citet{Macklin2019} solve the NCP monolithically with the elastic dynamics of deformable bodies by a nonsmooth Newton method.

More recently, augmented Lagrangian methods, notably ADMM \citep{Boyd2011}, have emerged as robust alternatives \citep{Tasora2021,Lee2025AL}.
In particular, the proximal ADMM of \citet{Carpentier2024} solves the exact NCP for rigid and compliant contact alike and remains robust on ill-conditioned problems.
It builds on Pinocchio \citep{Carpentier2019}, which computes the Cholesky factorization of the Delassus matrix efficiently, even for redundant constraints \citep{Carpentier2021}.
We adopt this solver for NCP contact (Section~\ref{sec::NCP}).

\subsection{Compliant Contact Models}
\label{sec::compliant}

Rigid contact is itself an idealization: real materials have finite stiffness and deform locally under load, so rigid and compliant models both approximate the physics \citep{Castro2025ICF}.
This is especially relevant in soft robotics, where the bodies in contact are often deformable.
Compliant models represent this deformation by a small penetration $\delta=(-\phi)^+$ and give the normal force as an algebraic function of $\delta$ and its rate $\dot\delta=-v_N$ \citep{Wriggers2006,Flores2022} (Figure~\ref{fig:related_contact_models}b inset, bottom).
Two common laws are a Kelvin--Voigt-like spring--damper and the Hunt and Crossley model \citep{HuntCrossley1975},
\begin{equation}
f_N=\big(k\,\delta+c\,\dot\delta\big)^+,
\qquad
f_N=k\,\delta\,(1+d\,\dot\delta)^+,
\label{eq:rw_compliant}
\end{equation}
with stiffness $k$, damping $c$, and dissipation $d$; the latter vanishes at first contact ($\delta=0$) and avoids a force jump at impact.
Friction is modeled by a regularized Coulomb law,
\begin{equation}
\bm{f}_T=-\mu f_N\,\frac{\bm{v}_T}{\sqrt{\|\bm{v}_T\|^2+\varepsilon_s^2}},
\label{eq:rw_regfriction}
\end{equation}
which is smooth at $\bm{v}_T=\bm{0}$ but allows a slow creep below the regularization speed $\varepsilon_s$ instead of exact stiction.
The stacked contact forces $\bm{f}_c(\q,\qd)$ are then explicit functions of the state, and no complementarity condition remains:
\begin{equation}
\M\qdd=\bm{\tau}+\bm{F}+\J_c^T\bm{f}_c.
\label{eq:rw_compliant_step}
\end{equation}

However, the contact stiffness can make the ordinary differential equation (ODE)~\eqref{eq:rw_compliant_step} stiff, so that explicit integrators require very small $h$.
Fully implicit schemes avoid this by solving the dynamics and the compliant contact forces together \citep{Geilinger2020,Larionov2024}.
Incremental potential contact (IPC) \citep{Li2020IPC} does so with a penetration-free barrier and lagged friction.
These methods are robust, but the collision geometry is recomputed in every iteration.

Alternatively, the step can be split as in Section~\ref{sec::complementarity}: the contact problem is solved once per step about the free velocity, with the geometry frozen at $\q_n$.
MuJoCo regularizes the CCP, which turns it into a compliant model with numerical parameters \citep{Todorov2011,Todorov2014}.
In Drake, the semi-analytic primal (SAP) formulation \citep{Castro2023SAP} gives this compliance a physical meaning and solves an unconstrained convex problem in $\qd_{n+1}$ by Newton's method.
Both, however, inherit the gliding artifact, lifting sliding bodies by $\mu h\|\bm{v}_T\|$ in the normal direction, and SAP is limited to linear compliance.
ICF \citep{Castro2025ICF}, also implemented in Drake, derive the impulses from convex potentials of the contact velocities, which accommodates nonlinear laws such as~\eqref{eq:rw_compliant}.
Its \textit{lagged} variant evaluates the normal force from the configuration and velocity at the start of the step and holds this magnitude fixed in the friction law.
This eliminates gliding but introduces an $\mathcal{O}(h)$ lag that can affect impacts, where normal forces change rapidly.
The present work builds on the lagged ICF (Section~\ref{sec::ICF}).

\subsection{Collision Detection}
\label{sec::rw_collision}

Both complementarity and compliant formulations take as input the collision kinematics of each collision pair, typically two convex proxies $A$ and $B$, i.e., convex shapes that stand in for the bodies, or parts of them, in collision detection.
These are fully determined by the proxy geometries and their relative pose $\bm{g}_{AB}=\bm{g}_A^{-1}\bm{g}_B\in SE(3)$, and consist of three quantities (Figure~\ref{fig:related_contact_models}b): the witness point $\bm{x}_A$, the contact normal $\hat{\bm{n}}$ pointing from $A$ to $B$, and the penetration $\delta$, or equivalently the gap (signed distance) $\phi=-\delta$; $\bm{x}_B=\bm{x}_A+\phi\,\hat{\bm{n}}$.

For rigid bodies, computing them is well established.
Complex geometries are decomposed into convex proxies \citep{Mamou2009}, candidate pairs are selected by bounding volumes, and the three quantities are returned by GJK-EPA, the Gilbert--Johnson--Keerthi algorithm \citep{GJK} combined with the Expanding Polytope Algorithm \citep{EPA} for overlapping shapes.
These algorithms are implemented in libraries such as the Flexible Collision Library (FCL) \citep{FCL} and its successor Coal \citep{Coal}, which is used in modern robotics simulators.

Soft bodies break this pipeline: their shape changes with the configuration, so convex decompositions and bounding volumes cannot be precomputed \citep{Teschner2005}, and a deformed body is generally not convex.
Soft-body simulators therefore rely on collision queries tailored to the body model, such as proximity zones between rod centerlines \citep{Durville2012} or bounding volume hierarchies over rod elements \citep{Spillmann_SCA2007}.
The present work instead keeps the rigid-body pipeline and extends GJK-EPA to rod-like soft bodies (Section~\ref{sec::LCD}).

\subsection{Contact in Cosserat Rod Robots}
\label{sec::soft_contact}

Finite element method (FEM) simulators describe arbitrary soft bodies including rod-like structures through nodal coordinates and impose contact as complementarity constraints on the deformed surface mesh or its tetrahedra \citep{Faure_2012,Coevoet2017,Menager2025}, but resolving slender bodies requires fine meshes with many degrees of freedom \citep{Armanini2023}.
Geometrically exact finite-element beams resolve contact between pairs of beam elements, mostly by penalty methods on the gap between their centerlines offset by the cross-section radii, at single closest points \citep{Wriggers1997,Zavarise2000}, at point pairs distributed along close regions \citep{Durville2012}, or with combined point and line contact \citep{Meier2017}.
Rod-based soft-robot simulators mostly use penalty contact: Elastica, built on discretized Cosserat rods, evaluates the penalty forces explicitly within its explicit time integration \citep{Gazzola_RSOS2018,Naughton_RAL_2021}, whereas DisMech \citep{Choi2024}, built on discrete elastic rods \citep{Bergou_ACM2008}, includes them in its implicit time step through the implicit contact model of \citet{Tong2023IMC}.
SoMo instead approximates continuum manipulators by rigid links connected through spring-loaded joints, using PyBullet for dynamics and contact resolution \citep{graule2020somo}.
Shooting-based Cosserat rod formulations have been coupled with penalty-based contact models, both quasi-statically \citep{Wiese2024} and dynamically against implicit surfaces \citep{Jilani2024}. Quasi-static contact with static friction has also been formulated using a linear complementarity problem (LCP) \citep{Shen2026LCP}.

Closest to this work are strain-parameterized models, which describe the rod by a few strain coordinates (Table~\ref{tab:related}).
Under piecewise constant curvature (PCC), \citet{Azizkhani2026} formulate contact as an LCP.
\citet{Graule2022} use PCC or Legendre-polynomial curvature in a planar, quasi-static setting and impose a single frictionless contact as a relaxed complementarity constraint within a nonlinear program for trajectory and grasp planning.
Under piecewise constant strain (PCS), \citet{Wong2025} limit contact forces in a planar control setting.
\citet{Shentu2026} discretize a Kirchhoff rod into segments of constant curvature and torsion, each realized as an elastic spherical joint between rigid links, so that the rod runs natively in MuJoCo with its regularized convex contact.
Using a piecewise linear strain (PLS) basis, which is a special case of GVS, \citet{Xun2024} interpolate the contact load linearly along the rod and pose Signorini contact with Coulomb friction as an NCP, which they smooth into equality constraints through a slack-variable reformulation.
The contact forces are then solved by Newton's method together with the implicit Euler dynamics in a single monolithic system.
Other GVS-based works model contact with penalty forces, either between spheres placed along the rod \citep{AlShehhi2025Trident} or between strictly convex implicit surfaces solved via a growth distance approach \citep{Mathew2026iDCOL}.
Overall, these works mostly consider a single soft body against rigid surroundings in quasi-static, slowly varying, or planar settings, each with its own contact model.

\subsection{Positioning of this Work}

This work exploits the rigid multibody structure of GVS \citep{Mathew2024} to model contact in hybrid soft--rigid robots.
Through a Lagrangian convex decomposition of the soft bodies, collision detection and collision kinematics are computed using GJK-EPA via an extended version of Coal \citep{Coal}, as for rigid bodies.
Contact is then resolved with both paradigms, the exact NCP-ADMM and the compliant lagged ICF, for highly dynamic, large-deformation robots with an IMEX time-stepping scheme \citep{Ascher1995IMEX}.
Robots with coordinate-controlled joints, closed chains, and length-controlled cables are also handled.
The model is implemented in the open-source physics engine SoRoSim++ \citep{SoRoSimpp}.

\begin{table*}[t]
\footnotesize\sf\centering
\caption{Contact in strain-parameterized models of soft robots. MPR: Minkowski portal refinement; PSC: piecewise smooth curvature; SAT: separating axis theorem. $^{a}$Run in MuJoCo; MuJoCo defaults are listed.}
\label{tab:related}
\setlength{\tabcolsep}{3.3pt}
\begin{tabular}{llllll}
\toprule
Work & Rod model & Collision detection & Contact law & Contact solver & Time integration \\
\midrule
\citet{Azizkhani2026} & PCC & MPR, disks & LCP & Semismooth Newton & Semi-implicit Euler \\
\citet{Graule2022} & PCC / PSC (planar) & Point--circle & Relaxed complementarity & SQP (SNOPT) & Quasi-static \\
\citet{Wong2025} & PCS (planar) & SAT, polygons & Spring--damper & -- & Explicit RK \\
\citet{Shentu2026}$^{a}$ & pseudo-rigid & GJK--EPA & Regularized CCP & Newton & Semi-implicit \\
\citet{Xun2024} & GVS (PLS) & Parametric surfaces & Smoothed NCP & Newton (monolithic) & Implicit Euler \\
\citet{AlShehhi2025Trident} & GVS & Sphere--sphere & Penalty & -- & Implicit \\
\citet{Mathew2026iDCOL} & GVS & Growth distance & Penalty & -- & Implicit \\
\textbf{This work} & \textbf{GVS} & \textbf{GJK--EPA} & \textbf{NCP / ICF} & \textbf{ADMM / Newton} & \textbf{Semi-implicit (IMEX)} \\
\bottomrule
\end{tabular}
\end{table*}

\begin{table*}[t]
\footnotesize\sf\centering
\caption{Principal notation used in the main text. Bold symbols denote vectors and matrices.}
\label{tab:notation}
\setlength{\tabcolsep}{3pt}
\renewcommand{\arraystretch}{1.1}
\newcommand{\ntgroup}[1]{\multicolumn{2}{@{}l}{\textbf{#1}}\\[1pt]}
\newcommand{\ntgap}{\addlinespace[4pt]}
\begin{minipage}[t]{0.485\textwidth}
\begin{tabular}[t]{@{}>{\raggedright\arraybackslash}p{0.235\linewidth}>{\raggedright\arraybackslash}p{0.74\linewidth}@{}}
\toprule
Symbol & Meaning \\
\midrule
\ntgroup{Indices}
$n$ & Time step \\
$i$ & Rigid joint or rod \\
$\alpha$ & Joint of the recursion (virtual or rigid) \\
$j$ & Contact \\
$a$ & Actuator or cable \\
$b$ & Closed-chain joint \\
\ntgap
\ntgroup{Coordinates and discretization}
$t,h$ & Time and time step \\
$X,L$ & Material coordinate and rod length \\
$\q,\qd,\qdd$ & Generalized coordinates and their rates \\
$n_{\mathrm{dof}},n_{\mathrm{dof},i}$ & Number of coordinates: total, of body $i$ \\
$n_p,\tilde n_p$ & Computational and collision points per rod \\
$X_\alpha,\Delta X_\alpha$ & Computational point and spacing \\
\ntgap
\ntgroup{GVS kinematics}
$\bm\xi,\bm\xi^*$ & Strain $[\bm k^T\;\bm p^T]^T$ and its reference \\
$\bm\Phi_\xi$ & Strain basis \\
$\bm g,\J,\bm\eta$ & Pose, Jacobian, and twist $\bm\eta=\J\qd$ of a frame \\
$\bm\Omega_\alpha,\bm S_\alpha$ & Twist and motion subspace of joint $\alpha$ \\
$\mathcal R_{\alpha,0},\mathcal R_{\alpha,1}$ & Start and end frames of joint $\alpha$ \\
$\bm g_{\mathrm o,\alpha}$ & Offset of $\mathcal R_{\alpha,0}$ from $\mathcal R_{\alpha-1,1}$ \\
$\bm{\mathcal M},\bm{\mathcal F}$ & Screw inertia and wrench \\
\ntgap
\ntgroup{Dynamics and time stepping}
$\M,\bm K,\bm D$ & Mass, stiffness, and damping matrices \\
$E,\nu,\rho,\upsilon$ & Young's modulus, Poisson's ratio, density, viscosity \\
$\bm\Sigma_K,\bm\Sigma_D$ & Cross-sectional stiffness and damping \\
$\bm F$ & Coriolis, gravity, and other non-contact forces \\
$\bm B,\bm u,n_a$ & Actuation matrix, inputs, and their number \\
$\bm d_a,\hat{\bm t}_a$ & Routing and path tangent of actuator $a$ \\
$\bm\tau$ & Internal and actuation forces $\bm B\bm u-\bm K\q-\bm D\qd$ \\
$\A$ & IMEX matrix $\M+h\bm D+h^2\bm K$ \\
$\qdf$ & Free velocity (contact-free step) \\
\bottomrule
\end{tabular}
\end{minipage}\hfill
\begin{minipage}[t]{0.485\textwidth}
\begin{tabular}[t]{@{}>{\raggedright\arraybackslash}p{0.235\linewidth}>{\raggedright\arraybackslash}p{0.74\linewidth}@{}}
\toprule
Symbol & Meaning \\
\midrule
\ntgroup{Collision geometry}
$\bm g_A,\bm g_{\mathrm p,A}$ & Pose and offset of proxy $A$ \\
$X_A$ & Collision point of proxy $A$ \\
$\bm g_{AB}$ & Pose of proxy $B$ relative to $A$ \\
$\bm x_A,\n$ & Witness point and normal from $A$ to $B$ \\
$\phi,\delta$ & Gap and penetration $\delta=(-\phi)^+$ \\
$\bm g_{c,j},\bm R_j$ & Pose and orientation of contact frame $\mathcal R_{c,j}$ \\
$\bm\eta_{c,j},\J_{c,j}$ & Twist $(\bm\omega_{c,j},\bm v_{c,j})$ of $B$ relative to $A$; Jacobian \\
$\bm v_c,\J_c$ & Stacked contact velocities and Jacobian \\
\ntgap
\ntgroup{Contact laws and solvers}
$f_N,\bm f_T,\bm f_c$ & Normal, friction, and stacked contact forces \\
$\bm\lambda_c,\bm b_c$ & Stacked contact impulses and offsets \\
$\bm\sigma_c$ & NCP residual; $\bm v_c-\bm b_c$ for rigid contact \\
$\bm G_c$ & Delassus matrix $\J_c\A^{-1}\J_c^T$ \\
$\mathcal K_c,\mathcal K_c^*,\bm\Gamma_c$ & Impulse cone, its dual, De Saxc\'e correction \\
$\mu,\mu_r,\mu_s$ & Friction, rolling, and spin coefficients \\
$k,c,d$ & Contact stiffness, damping, and dissipation \\
$\varepsilon_s,\varepsilon_\omega$ & Friction and rolling/spin regularizations \\
$\bar\lambda_{vN}$ & Lagged normal impulse (ICF) \\
$\ell_j,\bm H,\bm W_{c,j}$ & ICF potential, Hessian, impulse derivative \\
\ntgap
\ntgroup{Joint and actuation constraints}
$\bm\Phi_{\perp,b},n_{\mathrm{cl}}$ & Closure basis; number of closures \\
$\bm e,T_B$ & Closure residual; Baumgarte time constant \\
$l_a,y_a$ & Cable length and reeled-in displacement \\
$\q_k,\q_u,n_k$ & Known and unknown coordinates; number known \\
$\bm u_k,\bm u_u$ & Known and unknown inputs \\
\ntgap
\ntgroup{All rows: constraints and contacts}
$\bm\lambda,\J_\lambda,\bm b$ & Stacked impulses, Jacobian, and offsets \\
$\bm\sigma$ & Shifted velocity $\J_\lambda\qd_{n+1}-\bm b$ \\
\bottomrule
\end{tabular}
\end{minipage}
\par\smallskip
\parbox{\textwidth}{\raggedright
\textit{Subscripts:} $N,T$ normal, tangential; $v,\omega$ linear, angular; $k,u$ known, unknown; $c$, $\mathrm{cl}$, $\mathrm{jl}$, $\mathrm{len}$ contact, closure, joint-limit, and cable rows.
\textit{Superscripts:} $\mathrm f$ free step; $*$ reference (on $\bm\xi$) or dual (on $\mathcal K_c$).
\textit{Operators:} $\widehat{(\cdot)}$ maps $\mathbb{R}^6$ to $se(3)$; $\widetilde{(\cdot)}$ skew-symmetric matrix; $\mathrm{Ad},\mathrm{ad}$ and their duals $\mathrm{Ad}^*,\mathrm{ad}^*$ adjoint operators of $SE(3)$ (Appendix~\ref{app::GVS}); $(\cdot)^+=\max(\cdot,0)$.}
\end{table*}
\section{Unified Geometric Model}
\label{sec::GVS}

This section summarizes the GVS model \citep{Boyer_TRO2020, Mathew2024}, shows that it generalizes rigid-body dynamics, and introduces the implicit-explicit (IMEX) time-stepping scheme for hybrid soft--rigid robots with contact.
The principal notation used throughout the paper is collected in Table~\ref{tab:notation}.

\subsection{Strain-based Kinematics}
\label{sec::kinematics}

A Cosserat rod is a continuous stack of rigid cross-sections labeled by the material coordinate $X\in[0,L]$, with pose $\bm{g}(X,t)\in SE(3)$.
The strain field $\bm{\xi}(X,t)\in\mathbb{R}^6$ and the velocity twist $\bm{\eta}(X,t)\in\mathbb{R}^6$ are defined by
\begin{equation}
\bm{g}'=\bm{g}\,\widehat{\bm{\xi}},\qquad \dot{\bm{g}}=\bm{g}\,\widehat{\bm{\eta}},
\label{eq:g_pde}
\end{equation}
where $(\cdot)'$ and $\dot{(\cdot)}$ are the derivatives with respect to $X$ and $t$, $\widehat{(\cdot)}$ maps $\mathbb{R}^6$ to $se(3)$ (Appendix~\ref{app::GVS}), and $\bm{\xi}=[\bm{k}^T\;\bm{p}^T]^T$ gathers the angular (bending, torsion) and linear (stretch, shear) space twists (Cosserat rod strains).
GVS parameterizes the strain field with the generalized coordinates $\q$:
\begin{equation}
\bm{\xi}(X,\q)=\bm{\Phi}_\xi(X)\q+\bm{\xi}^*(X)
\label{eq:GVS_strain}
\end{equation}
where $\bm{\Phi}_\xi$ is the strain basis and $\bm{\xi}^*$ the reference space twists.
The basis can be global, with functions such as polynomials spanning the whole rod, or local, with ``FEM-like'' nodal shape functions whose generalized coordinates are the strains at the nodes \citep{Mathew2024}.
Depending on the application, any strain component can be excluded by setting the corresponding rows of $\bm{\Phi}_\xi$ to zero.
Existing strain parameterizations, such as PCC \citep{Webster_IJRR2010}, piecewise affine curvature \citep{Stella2023PAC}, polynomial curvature \citep{Cosimo2020}, PCS \citep{Renda_TRO2018}, and PLS \citep{Li2023a}, are thus special cases of GVS.
A rigid (lumped) joint is also a special case of GVS: a fictitious rod on $X\in[0,1]$ with a constant $\bm{\Phi}_\xi$ (e.g., $\bm{\Phi}_\xi=[1\;0\;0\;0\;0\;0]^T$ for a revolute joint about $x$), for which~\eqref{eq:g_pde} integrates to the exponential map $\exp(\widehat{\bm{\xi}})$ of the joint \citep{ModernRobotics}.

\begin{figure}[t]
\centering
\includegraphics[width=\columnwidth]{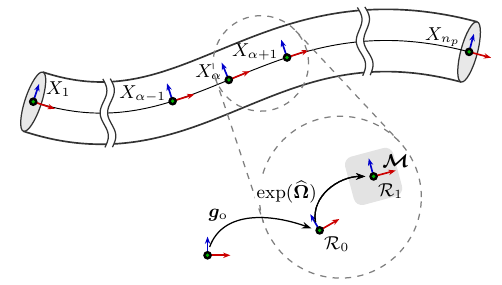}
\caption{Rigid--soft equivalence in GVS. Discretized at its computational points $X_1,\dots,X_{n_p}$, a soft rod becomes a serial chain of rigid cross-sections linked by virtual joints. Inset: the generic joint shared by rigid and soft bodies. A constant offset $\bm{g}_{\mathrm{o}}$ places the start frame $\mathcal{R}_0$ of the joint, the joint transformation $\exp(\widehat{\bm{\Omega}})$ moves its end frame $\mathcal{R}_1$, and $\bm{\mathcal{M}}$ is the inertia lumped at $\mathcal{R}_1$. For the virtual joint $\alpha$ of the rod, $\mathcal{R}_0$ and $\mathcal{R}_1$ are the cross-sections at $X_\alpha$ and $X_{\alpha+1}$, $\bm{\Omega}_\alpha$ is the Magnus expansion of the strain between them, and $\bm{g}_{\mathrm{o}}=\bm{I}_4$ except for the first joint.}
\label{fig:equivalence}
\end{figure}

For a soft rod, $\bm{\xi}$ varies along $X$, and the solution of~\eqref{eq:g_pde} is $\bm{g}(X)=\bm{g}(0)\exp\big(\widehat{\bm{\Omega}}(X)\big)$, where the Magnus expansion $\bm{\Omega}$ is an infinite series of nested Lie brackets of $\bm{\xi}$.
In practice, the rod is discretized at $n_p$ computational points $X_\alpha$ (Figure~\ref{fig:equivalence}), and between consecutive points, with $\Delta X_\alpha=X_{\alpha+1}-X_\alpha$, the fourth-order Zanna collocation \citep{Zanna_JNA1999} approximates the Magnus expansion as
\begin{equation}
\bm{\Omega}_\alpha(\q)=\frac{\Delta X_\alpha}{2}\big(\bm{\xi}_{1}+\bm{\xi}_{2}\big)+\frac{\sqrt{3}\Delta X_\alpha^2}{12}\,\mathrm{ad}_{\bm{\xi}_{1}}\bm{\xi}_{2},
\label{eq:magnus}
\end{equation}
with $\bm{\xi}_{1,2}$ evaluated at $X_\alpha+(1/2\mp\sqrt{3}/6)\Delta X_\alpha$, and $\mathrm{ad}$ the adjoint operator of $se(3)$; this and the other operators of $SE(3)$ used below ($\mathrm{ad}^*$, $\mathrm{Ad}$, $\mathrm{Ad}^*$) are defined in Appendix~\ref{app::GVS}.
A convenient choice for $X_\alpha$ is the two ends of the rod together with the quadrature points used to integrate the inertial and elastic forces along the rod.
The rod is thus a series of $n_p-1$ \textit{virtual joints} (Figure~\ref{fig:equivalence}): joint $\alpha$ has joint twist $\bm{\Omega}_\alpha$, and the inertia lumped at its end is the quadrature contribution $\bm{\mathcal{M}}_{\alpha,1}=w_{\alpha+1}\overline{\bm{\mathcal{M}}}(X_{\alpha+1})$, where $w$ is the quadrature weight and $\overline{\bm{\mathcal{M}}}(X)$ the cross-sectional screw inertia per unit length.

Unlike typical rigid joints, $\bm{\Omega}_\alpha$ is nonlinear in $\q$, and all virtual joints of a rod share a common set of coordinates.
The time derivative of~\eqref{eq:magnus} is $\dot{\bm{\Omega}}_\alpha=\bm{Z}_\alpha\qd$, where $\bm{Z}_\alpha=\partial\bm{\Omega}_\alpha/\partial\q$, which defines the joint motion subspace $\bm{S}_\alpha=\bm{T}_{\bm{\Omega}_\alpha}\bm{Z}_\alpha$, where $\bm{T}$ is the tangent operator of the exponential map of $SE(3)$ (Appendix~\ref{app::GVS}).
A rigid joint is the case $n_p=2$ of its fictitious rod: its strain $\bm{\xi}_\alpha=\bm{\Phi}_{\xi,\alpha}\q$ is constant, so~\eqref{eq:magnus} is exact with $\bm{\Omega}_\alpha=\bm{\xi}_\alpha$ and $\bm{Z}_\alpha=\bm{\Phi}_{\xi,\alpha}$, and for a 1D joint $\bm{T}_{\bm{\Omega}_\alpha}\dot{\bm{\Omega}}_\alpha=\dot{\bm{\Omega}}_\alpha$, so that $\bm{S}_\alpha=\bm{\Phi}_{\xi,\alpha}$.

Rigid and virtual joints therefore share the same recursion.
Joint $\alpha$ moves its end frame $\mathcal{R}_{\alpha,1}$ relative to its start frame $\mathcal{R}_{\alpha,0}$, which is fixed to the end frame $\mathcal{R}_{\alpha-1,1}$ of the previous joint by a constant offset $\bm{g}_{\mathrm{o},\alpha}$.
With $\bm{g}$ and $\J$ the pose and geometric Jacobian of each frame ($\bm{\eta}=\J\qd$),
\begin{subequations}
\label{eq:recursion}
\begin{align}
\bm{g}_{\alpha,1}&=\bm{g}_{\alpha-1,1}\,\bm{g}_{\mathrm{o},\alpha}\exp\!\big(\widehat{\bm{\Omega}}_\alpha\big),
\label{eq:magnus_step}\\
\J_{\alpha,1}&=\mathrm{Ad}^{-1}_{\exp(\widehat{\bm{\Omega}}_\alpha)}\big(\mathrm{Ad}^{-1}_{\bm{g}_{\mathrm{o},\alpha}}\J_{\alpha-1,1}+\bm{S}_\alpha\big).
\label{eq:jacobian_recursion}
\end{align}
\end{subequations}
Except for the first, which places the rod relative to the previous joint, virtual joints have no offset, $\bm{g}_{\mathrm{o}}=\bm{I}_4$, so $\mathcal{R}_{\alpha,1}=\mathcal{R}_{\alpha+1,0}\equiv\mathcal{R}_{\alpha+1}$ is the cross-sectional frame at $X_{\alpha+1}$, with pose $\bm{g}_{\alpha+1}$ and Jacobian $\J_{\alpha+1}$.
Finally, the velocity and acceleration twists, $\bm{\eta}$ and $\dot{\bm{\eta}}$, of the frames of both rods and rigid joints follow from the forward pass of rigid multibody systems \citep{Featherstone}.

\subsection{Constraint-free Multibody Dynamics}
\label{sec::dynamics}

Projecting the dynamics with the geometric Jacobians \citep[Kane's method;][]{DAlembertKane} gives the constraint-free equations of motion
\begin{equation}
\M(\q)\qdd+\bm{D}\qd+\bm{K}\q=\bm{B}(\q)\bm{u}+\bm{F}(\q,\qd),
\label{eq:EOM}
\end{equation}
where $\M\in\mathbb{R}^{n_{\mathrm{dof}}\times n_{\mathrm{dof}}}$ and $\bm{F}\in\mathbb{R}^{n_{\mathrm{dof}}}$ are as in Section~\ref{sec::complementarity}, $\bm{D},\bm{K}\in\mathbb{R}^{n_{\mathrm{dof}}\times n_{\mathrm{dof}}}$ are the damping and stiffness matrices, and $\bm{B}\in\mathbb{R}^{n_{\mathrm{dof}}\times n_a}$ maps the $n_a$ actuator inputs $\bm{u}$ to the actuation force $\bm{B}\bm{u}$. Here, $\bm{\tau}=\bm{B}\bm{u}-\bm{K}\q-\bm{D}\qd$.
Each matrix is assembled block by block over the joints and rods $i$, with coordinates $\q_i\in\mathbb{R}^{n_{\mathrm{dof},i}}$.

As for rigid multibody systems, $\bm{F}$ and $\M$ are computed by the recursive Newton--Euler algorithm (RNEA) \citep{Featherstone,mathew2026}.
The forward pass of Section~\ref{sec::kinematics}, with $\qdd=\bm{0}$, allows us to compute the Coriolis, centrifugal, and gravitational wrench applied to the inertia lumped at each end frame $\mathcal{R}_{\alpha,1}$,
\begin{equation}
\bm{\mathcal{F}}_\alpha=\bm{\mathcal{M}}_{\alpha,1}\dot{\bm{\eta}}_{\alpha,1}+\mathrm{ad}^*_{\bm{\eta}_{\alpha,1}}\bm{\mathcal{M}}_{\alpha,1}\bm{\eta}_{\alpha,1}-\bm{\mathcal{M}}_{\alpha,1}\mathrm{Ad}^{-1}_{\bm{g}_{\alpha,1}}\bm{\mathcal{G}},
\label{eq:point_wrench}
\end{equation}
where $\bm{\mathcal{G}}=[\bm{0}^T\;\bm{a}_g^T]^T$, with $\bm{a}_g$ the gravitational acceleration in the global frame; other external wrenches can be subtracted from~\eqref{eq:point_wrench} in the same way.
The backward pass then accumulates, from the tip, the composite wrench $\bm{\mathcal{F}}^C_\alpha$ of all bodies beyond joint $\alpha$, expressed in its start frame $\mathcal{R}_{\alpha,0}$, which is then projected onto the generalized coordinates by $\bm{S}_\alpha$:
\begin{subequations}
\label{eq:RNEA}
\begin{align}
\bm{\mathcal{F}}^C_\alpha&=\mathrm{Ad}^*_{\exp(\widehat{\bm{\Omega}}_\alpha)}\big(\bm{\mathcal{F}}_\alpha+\mathrm{Ad}^*_{\bm{g}_{\mathrm{o},\alpha+1}}\bm{\mathcal{F}}^C_{\alpha+1}\big),\\
\bm{F}_i&=-\sum_{\alpha\in i}\bm{S}_\alpha^T\bm{\mathcal{F}}^C_\alpha,
\end{align}
\end{subequations}
where $\bm{F}_i$ are the rows of $\bm{F}$ associated with $\q_i$, and $\bm{S}_\alpha\in\mathbb{R}^{6\times n_{\mathrm{dof},i}}$.
The rows of the mass matrix follow from the same recursive pass:
\begin{subequations}
\label{eq:mass_recursion}
\begin{align}
\frac{\partial\bm{\mathcal{F}}^C_\alpha}{\partial\qdd}&=\mathrm{Ad}^*_{\exp(\widehat{\bm{\Omega}}_\alpha)}\Big(\bm{\mathcal{M}}_{\alpha,1}\J_{\alpha,1}+\mathrm{Ad}^*_{\bm{g}_{\mathrm{o},\alpha+1}}\frac{\partial\bm{\mathcal{F}}^C_{\alpha+1}}{\partial\qdd}\Big),\\
\M_i&=\sum_{\alpha\in i}\bm{S}_\alpha^T\frac{\partial\bm{\mathcal{F}}^C_\alpha}{\partial\qdd}.
\end{align}
\end{subequations}
The soft bodies follow a linear elastic law with Kelvin--Voigt damping, so that $\bm{K}$ and $\bm{D}$ are constant and block diagonal, with the blocks of soft body $i$
\begin{subequations}
\label{eq:KD}
\begin{align}
\bm{K}_i&=\int_0^{L_i}\bm{\Phi}_{\xi,i}^T\bm{\Sigma}_{K,i}\bm{\Phi}_{\xi,i}\,dX,
\label{eq:K}\\
\bm{D}_i&=\int_0^{L_i}\bm{\Phi}_{\xi,i}^T\bm{\Sigma}_{D,i}\bm{\Phi}_{\xi,i}\,dX,
\label{eq:D}
\end{align}
\end{subequations}
precomputed, where $\bm{\Sigma}_{K,i}$ and $\bm{\Sigma}_{D,i}$ are the cross-sectional stiffness and damping matrices.
The actuation matrix is assembled by row blocks $\bm{B}_i\in\mathbb{R}^{n_{\mathrm{dof},i}\times n_a}$, whose nonzero columns correspond to the actuators acting on joint or rod $i$.
Soft bodies are actuated by thread-like actuators routed along the rod, which model both cables and linear pneumatic channels \citep{Renda_RAL2020}.
For actuator $a$, routed at $\bm{d}_a(X)$ in the cross-section, the $a$-th column of $\bm{B}_i$ is
\begin{equation}
\bm{B}_{i,a}=\int_0^{L_i}\bm{\Phi}_{\xi,i}^T\begin{bmatrix}\widetilde{\bm{d}}_a\hat{\bm{t}}_a\\\hat{\bm{t}}_a\end{bmatrix}dX,\qquad
\hat{\bm{t}}_a=\frac{\bm{p}+\widetilde{\bm{k}}\bm{d}_a+\bm{d}_a'}{\|\bm{p}+\widetilde{\bm{k}}\bm{d}_a+\bm{d}_a'\|},
\label{eq:actuation}
\end{equation}
where $\widetilde{(\cdot)}$ is the skew-symmetric operator, $\hat{\bm{t}}_a(X,\q)$ is the unit tangent of the actuator path in the local frame, and $u_a$ is the actuator force, negative for a pulling cable and positive for a pressurized channel.

\subsection{Time Stepping}
\label{sec::time_stepping}

The elastic and damping forces $\bm{K}\q$ and $\bm{D}\qd$ often make~\eqref{eq:EOM} stiff, restricting explicit integrators to small steps.
Implicit integrators remove this restriction: \citet{BoyerTRO2023} used a Newmark scheme with a tangent inverse dynamics algorithm derived before applying the GVS reduction, and \citet{mathew2026} used the implicit solvers of MATLAB and the Newmark-$\beta$ scheme, driven by the analytical derivatives of a model first reduced with GVS.
Each step, however, requires Newton iterations, each with a derivative evaluation and a factorization.

This work adopts instead a semi-implicit IMEX scheme \citep{Ascher1995IMEX}, which treats only $\bm{K}\q$ and $\bm{D}\qd$ implicitly.
It assumes that the remaining terms, i.e., the inertial, Coriolis, gravitational, and actuation forces, are not stiff: their linearization about the current state has time scales much longer than $h$.
This time-scale separation is taken as a working assumption.
Evaluating $\M$, $\bm{F}$, and $\bm{B}$ in~\eqref{eq:EOM} at $(\q_n,\qd_n)$, and $\bm{K}\q$ and $\bm{D}\qd$ at $t_{n+1}$, with $\q_{n+1}=\q_n+h\qd_{n+1}$, gives the linearly implicit step
\begin{equation}
\begin{aligned}
\A\,\qd_{n+1}&=\M\qd_n+h\big(\bm{B}\bm{u}+\bm{F}-\bm{K}\q_n\big),\\
\A&=\M+h\bm{D}+h^2\bm{K},
\end{aligned}
\label{eq:imex}
\end{equation}
which requires a single symmetric positive definite (SPD) solve per step.
Its accuracy degrades when the configuration changes significantly within a step, so fast motions require a sufficiently small $h$.

\subsection{Contact Formulation in Strain Coordinates}
\label{sec::contact_stepping}

With contact, the equations of motion~\eqref{eq:EOM} become
\begin{equation}
\M\qdd+\bm{D}\qd+\bm{K}\q=\bm{B}\bm{u}+\bm{F}+\J_c^T\bm{f}_c,
\label{eq:EOM_contact}
\end{equation}
where $\bm{f}_c$ stacks the contact forces, and $\J_c$ is derived in Section~\ref{sec::contact_kinematics}.
The forces follow either a rigid contact law (Section~\ref{sec::complementarity}), or a compliant law (Section~\ref{sec::compliant}).
A fully implicit discretization of~\eqref{eq:EOM_contact} would require collision detection and contact resolution at every Newton iteration, on functions that are not smooth as contacts appear, vanish, or switch between stick and slip.
Contact is therefore treated \textit{explicitly in $\q$ and implicitly in $\qd$}, as in rigid-body time stepping: the contact geometry (gaps, points, normals, and $\J_c$) is evaluated once at $\q_n$, while the impulses $\bm{\lambda}_c$ depend on $\qd_{n+1}$.
With the IMEX scheme~\eqref{eq:imex}, a step reads
\begin{equation}
\A\,\qd_{n+1}=\M\qd_n+h\big(\bm{B}\bm{u}+\bm{F}-\bm{K}\q_n\big)+\J_c^T\bm{\lambda}_c,
\label{eq:imex_contact}
\end{equation}
which is the step~\eqref{eq:rw_dynamics} with the elastic and damping parts of $\bm{\tau}$ taken implicitly and moved into $\A$.
The impulses $\bm{\lambda}_c$ depend on the contact velocity $\bm{v}_c$ through the cone complementarity~\eqref{eq:rw_cone} for rigid contact, or as $\bm{\lambda}_c=h\bm{f}_c(\bm{v}_c)$ for compliant contact.
Since~\eqref{eq:imex_contact} is linear in $\qd_{n+1}$ for given impulses, it splits into a contact-free step, which gives the \textit{free} velocity $\qdf$, and a contact correction:
\begin{subequations}
\label{eq:split_timestep}
\begin{align}
\A\,\qdf&=\M\qd_n+h\big(\bm{B}\bm{u}+\bm{F}-\bm{K}\q_n\big),
\label{eq:free}\\
\A\,(\qd_{n+1}-\qdf)&=\J_c^T\bm{\lambda}_c.
\label{eq:momentum}
\end{align}
\end{subequations}
For rigid contact, substituting $\bm{v}_c=\J_c\qdf+\bm{G}_c\bm{\lambda}_c$ yields the NCP~\eqref{eq:rw_NCP}, with $\M$ replaced by $\A$ in the Delassus matrix, i.e., $\bm{G}_c=\J_c\A^{-1}\J_c^T$.
For compliant contact,~\eqref{eq:momentum} is the optimality condition of a convex problem in $\qd_{n+1}$.
Because both stages use the same matrix $\A$, adding them recovers~\eqref{eq:imex_contact} exactly, so the split introduces no approximation.
All the nonlinearity of contact is then confined to a small problem in the contact impulses, which is solved once per step, with no outer iterations on the dynamics and a single evaluation of the collision kinematics at $\q_n$.
Moreover, since $\A$ is SPD, both the NCP and the convex compliant problem are well posed.
Algorithm~\ref{alg:step} summarizes a simulation step.

\begin{algorithm}[t]
\caption{Contact-implicit time step}
\label{alg:step}
\KwIn{$(\q_n,\qd_n)$, inputs $\bm{u}_n$, step $h$}
\KwOut{$(\q_{n+1},\qd_{n+1})$, impulses $\bm{\lambda}_c$}
Forward pass at $(\q_n,\qd_n)$: poses, Jacobians, and twists~\eqref{eq:recursion}\;
Backward pass: $\bm{F}$ and $\M$ by~\eqref{eq:RNEA} and~\eqref{eq:mass_recursion}; actuation $\bm{B}\bm{u}_n$\;
Collision detection at $\q_n$\;
Free step: $\qdf$ by~\eqref{eq:free}\;
Contact: $\bm{\lambda}_c$ and $\qd_{n+1}$ from~\eqref{eq:momentum} by NCP-ADMM or ICF (Section~\ref{sec::contact})\;
Update $\q_{n+1}=\q_n+h\,\qd_{n+1}$;
\end{algorithm}

\section{Collision and Contact Modeling}
\label{sec::contact}

This section follows the steps of Algorithm~\ref{alg:step}.
We establish a collision model for deformable rods and present two contact resolution methods (NCP-ADMM and ICF) adapted to strain-based modeling.

\subsection{Lagrangian Convex Decomposition}
\label{sec::LCD}

\begin{figure*}[t]
\centering
\includegraphics[width=\textwidth]{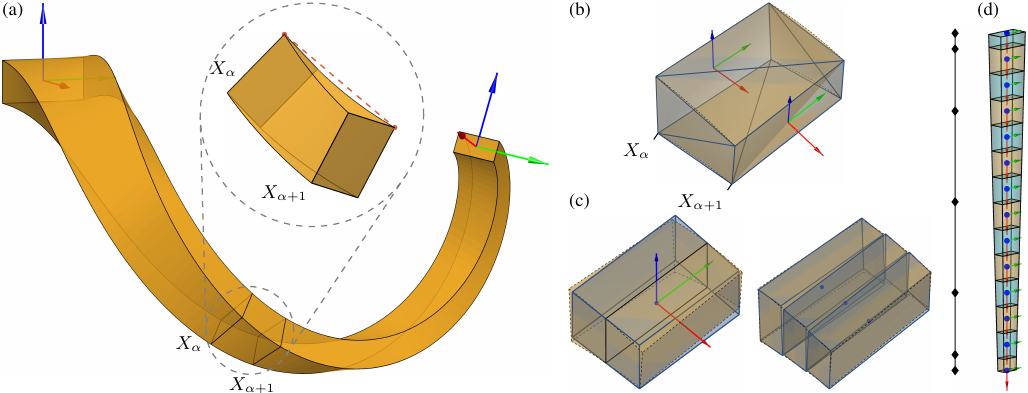}
\caption{Collision geometry of a tapered rectangular soft rod with an arbitrary strain field.
(a) The element between computational points $X_\alpha$ and $X_{\alpha+1}$ (inset) is not convex: the segment joining two of its surface points (red, dashed) lies outside it.
(b) Convex hull of the cross-sections at $X_\alpha$ and $X_{\alpha+1}$, with their frames.
(c) LCD with one (left) and three (right) rigid proxies over the same element (dashed), each posed by the frame at its collision point (blue).
(d) Proxies (alternating colors) in the reference configuration with the dual discretization: $\tilde{n}_p=14$ equally spaced collision points (blue) and, beside the rod, $n_p=7$ computational points (five Gauss quadrature points and the two ends).}
\label{fig:LCD}
\end{figure*}

Collision detection with GJK-EPA requires convex shapes, and dividing a deformed rod into elements between consecutive computational points $X_\alpha$ and $X_{\alpha+1}$ may not resolve this: under torsional strain, an element is not convex however short it is (Figure~\ref{fig:LCD}a).
Accepting an approximation, one can take the convex hull of two consecutive cross-sections (Figure~\ref{fig:LCD}b).
The hull, however, must be rebuilt for every configuration $\q_n$.
Moreover, frames and Jacobians are defined only at $X_\alpha$ and $X_{\alpha+1}$, whereas a contact point on the hull can lie anywhere between them, so its Jacobian would have to be interpolated from those at $X_\alpha$ and $X_{\alpha+1}$.

Instead of convexifying the deformed rod, we approximate it by a \textit{Lagrangian convex decomposition} (LCD): convex proxies of fixed shape, defined once in the reference configuration and carried rigidly by the material frames, one per computational point $X_\alpha$ (Figure~\ref{fig:LCD}c) \citep[cf.][]{Tschisgale2019}.
The proxy spans the material interval between the midpoints with its neighbors, $[X_\alpha-\Delta X_{\alpha-1}/2,\,X_\alpha+\Delta X_\alpha/2]$, and the end proxies span $[0,\,\Delta X_1/2]$ and $[L-\Delta X_{n_p-1}/2,\,L]$, so that the proxies cover the rod from end to end (Figure~\ref{fig:LCD}d).
The proxy is a cylinder for a circular cross-section and a box for a rectangular one, which become a truncated cone and a hexahedron if the cross-section varies along the rod, and, in general, the convex polytope spanned by the reference cross-sections at the ends of its interval.
As for a rigid body, the pose of a proxy $A$ follows the frame at its \textit{collision point} $X_A$, here $X_A=X_\alpha$,
\begin{equation}
\bm{g}_A(\q)=\bm{g}(X_A,\q)\,\bm{g}_{\mathrm{p},A},
\label{eq:LCD}
\end{equation}
where the constant proxy offset $\bm{g}_{\mathrm{p},A}$ places the proxy relative to that frame.

Tying the collision points to the computational points, however, couples the resolution of the collision geometry to that of the dynamics, although the two serve different purposes: the proxies must follow the shape of the rod near contact, whereas the computational points need only resolve the contact-free dynamics.
We therefore propose a \textit{dual discretization}, in which the proxies are placed, by the same rule, on $\tilde{n}_p$ equally spaced collision points, independent of the computational points.
The frame at a collision point $X_A\in[X_\alpha,\,X_{\alpha+1})$ follows from that at $X_\alpha$ by one further step of~\eqref{eq:recursion},
\begin{equation}
\begin{aligned}
\bm{g}(X_A)&=\bm{g}_\alpha\exp\!\big(\widehat{\bm{\Omega}}_A\big),\\
\J(X_A)&=\mathrm{Ad}^{-1}_{\exp(\widehat{\bm{\Omega}}_A)}\big(\J_\alpha+\bm{S}_A\big),
\end{aligned}
\label{eq:collision_frame}
\end{equation}
where $\bm{\Omega}_A$ is given by~\eqref{eq:magnus} over the sub-interval $[X_\alpha,\,X_A]$ and $\bm{S}_A$ is its motion subspace.
The pose is updated at every step, whereas the Jacobian is computed only when the proxy is in contact.

With rigid links and the static environment modeled by convex primitives or convex decompositions, every collision body is a rigid convex body welded to a frame of the robot.
LCD thus avoids convex hull computation at runtime and gives the contact Jacobians the rigid-body form.
The price is geometric: the proxies do not deform with the rod, so neighboring proxies no longer meet exactly and the collision surface is discontinuous; e.g., axial elongation opens gaps between them and compression creates overlaps.
This discrepancy grows with deformation and decreases as the collision points are refined (Figure~\ref{fig:LCD}c).
The dual discretization allows this refinement without increasing the cost of the free step, and we accept the remaining discrepancy as a modeling choice.

\subsection{Collision Detection}

LCD makes the standard rigid-body pipeline of Section~\ref{sec::rw_collision} directly applicable, so any rigid-body collision library can be used.
We use a fork of Coal \citep{Coal}, to which we added a truncated cone primitive for circular rods with varying cross-section.
Once the collision model of the hybrid robot is built, the collision pairs are generated, excluding neighboring proxies of the same rod.
In the broad phase, each proxy is enclosed in an axis-aligned bounding box (AABB), i.e., the smallest box with edges parallel to the world axes, inflated by a margin, and only the pairs whose boxes overlap are kept.
In the narrow phase, GJK-EPA takes the shapes of proxies $A$ and $B$ and their relative pose $\bm{g}_{AB}$ from~\eqref{eq:LCD} at $\q_n$, and returns the witness point $\bm{x}_A$, the normal $\n$, and the gap $\phi$.
Pairs with $\phi$ below a speculative margin (5\,mm by default) are passed to contact resolution.
Both phases are warm-started from the previous step: the broad phase re-sorts the boxes along one axis from their previous order, which is nearly linear in the number of proxies when the motion is smooth, and GJK starts from the search direction at which it ended for the same pair.
Depending on the configuration and geometry of the proxies, line and patch contacts are also handled.

\subsection{Contact Jacobian}
\label{sec::contact_kinematics}

\begin{figure}[t]
\centering
\includegraphics[width=\columnwidth]{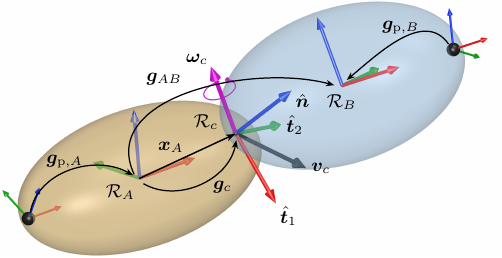}
\caption{Contact kinematics between proxies $A$ and $B$ (index $j$ omitted). Each proxy frame is offset by $\bm{g}_{\mathrm{p},A}$ or $\bm{g}_{\mathrm{p},B}$ from the frame at its collision point, and $\bm{g}_{AB}$ is their relative pose. The pose $\bm{g}_c$ of the contact frame $\mathcal{R}_c$ relative to $A$ is defined by the witness point $\bm{x}_A$, the normal $\hat{\bm{n}}$ from $A$ to $B$, and the tangents $\hat{\bm{t}}_1$ and $\hat{\bm{t}}_2$. The vectors $\bm{v}_c$ and $\bm{\omega}_c$ are the linear and angular velocities of $B$ relative to $A$ in $\mathcal{R}_{c}$.}
\label{fig:contact_frame}
\end{figure}

For a contact $j$ between proxies $A$ and $B$, with witness point $\bm{x}_A$ and normal $\n$ from $A$ to $B$ in the frame of $A$, we place a contact frame $\mathcal{R}_{c,j}$ at $\bm{x}_A$ with orientation $\bm{R}_j=[\hat{\bm{t}}_1\;\hat{\bm{t}}_2\;\n]$, where the tangents $\hat{\bm{t}}_1$ and $\hat{\bm{t}}_2$ complete $\n$ to a right-handed orthonormal basis, i.e., with pose $\bm{g}_{c,j}=(\bm{R}_j,\bm{x}_A)\in SE(3)$ relative to $A$ (Figure~\ref{fig:contact_frame}).
The relative velocity of $B$ with respect to $A$, expressed in $\mathcal{R}_{c,j}$, is then
\begin{equation}
\begin{aligned}
\bm{\eta}_{c,j}&=\begin{bmatrix}\bm{\omega}_{c,j}\\ \bm{v}_{c,j}\end{bmatrix}=\J_{c,j}\,\qd,\qquad \J_{c,j}=\begin{bmatrix}\J_{\omega,j}\\ \J_{v,j}\end{bmatrix},\\
\J_{c,j}&=\mathrm{Ad}^{-1}_{\bm{g}_{c,j}}\big(\mathrm{Ad}_{\bm{g}_{AB}}\J_B-\J_A\big),
\end{aligned}
\label{eq:Jc}
\end{equation}
where $\J_A$ and $\J_B$ are the Jacobians of the proxies, each expressed in its own frame, e.g., $\J_A=\mathrm{Ad}^{-1}_{\bm{g}_{\mathrm{p},A}}\J(X_A)$ from~\eqref{eq:LCD} and~\eqref{eq:collision_frame}.
These expressions are identical for soft and rigid bodies.
The linear part $\bm{v}_{c,j}=[\bm{v}_{T,j}^T\;v_{N,j}]^T$ gathers the slip velocity and the normal velocity, with $v_{N,j}>0$ for separation, and the angular part $\bm{\omega}_{c,j}=[\bm{\omega}_{T,j}^T\;\omega_{N,j}]^T$ the rolling velocity and the spin rate.
The conjugate impulse $\bm{\lambda}_{c,j}=[\bm{\lambda}_{\omega,j}^T\;\bm{\lambda}_{v,j}^T]^T$ splits likewise into the rolling and spin angular impulses $\bm{\lambda}_{\omega,j}=[\bm{\lambda}_{\omega T,j}^T\;\lambda_{\omega N,j}]^T$ and the friction and normal impulses $\bm{\lambda}_{v,j}=[\bm{\lambda}_{vT,j}^T\;\lambda_{vN,j}]^T$.
Stacking $\J_{c,j}$ and $\bm{\lambda}_{c,j}$ over all contacts gives $\J_c$ and $\bm{\lambda}_c$ in~\eqref{eq:imex_contact}; a contact without rolling or spin resistance keeps only its linear rows.
Algorithm~\ref{alg:collision} summarizes the collision stage, i.e., step~3 of Algorithm~\ref{alg:step}.

\begin{algorithm}[t]
\caption{Collision stage}
\label{alg:collision}
\KwIn{$\q_n$, frames $\bm{g}_\alpha$ and Jacobians $\J_\alpha$ from the forward pass}
\KwOut{contacts $j$: $\bm{x}_A$, $\n$, $\phi$, and $\J_c$}
Poses $\bm{g}_A$ of all proxies by~\eqref{eq:LCD}, with $\bm{g}(X_A)$ by~\eqref{eq:collision_frame}\;
Broad phase: pairs $(A,B)$ with overlapping inflated AABBs\;
Narrow phase: $\bm{x}_A$, $\n$, and $\phi$ by GJK-EPA\;
Selection: pairs with $\phi$ below the speculative margin\;
Contact Jacobians $\J_{c,j}$ by~\eqref{eq:Jc}, with $\J(X_A)$ and $\J(X_B)$ by~\eqref{eq:collision_frame} for the selected pairs only\;
\end{algorithm}

\subsection{Contact Resolution I: NCP-ADMM}
\label{sec::NCP}

For rigid contact, the impulses $\bm{\lambda}_c$ solve the NCP~\eqref{eq:rw_NCP} with $\M$ replaced by $\A$,
\begin{equation}
\begin{aligned}
&\bm{\sigma}_c=\bm{G}_c\bm{\lambda}_c+\J_c\qdf-\bm{b}_c,\qquad \bm{G}_c=\J_c\A^{-1}\J_c^T,\\
&\mathcal{K}_c\ni\bm{\lambda}_c\;\perp\;\bm{\sigma}_c+\bm{\Gamma}_c(\bm{\sigma}_c)\in\mathcal{K}_c^*,
\end{aligned}
\label{eq:NCP_ext}
\end{equation}
where the offset $\bm{b}_c$ has zero angular entries.
We solve this NCP with the proximal ADMM of \citet{Carpentier2024}, as implemented in Pinocchio.
Each iteration projects the impulses onto their friction cones in closed form, solves a regularized linear system, and updates the dual variable, while an adaptive penalty balances the residuals.
Both the impulses and the penalty are warm-started from the previous step; as in the Simple simulator built on Pinocchio \citep{Lidec2025}, each impulse is taken from the closest contact point of the same pair.
The converged impulses then update the velocity through~\eqref{eq:momentum}, $\qd_{n+1}=\qdf+\A^{-1}\J_c^T\bm{\lambda}_c$.

Point contact with Coulomb friction does not resist rolling or spinning.
We therefore bound the rolling and spin angular impulses by the normal impulse, so that each contact impulse lies in the extended friction cone
\begin{equation}
\begin{aligned}
\mathcal{K}_{c,j}=\big\{\bm{\lambda}_{c,j}:\;&\|\bm{\lambda}_{vT,j}\|\leq\mu\lambda_{vN,j},\ \|\bm{\lambda}_{\omega T,j}\|\leq\mu_r\lambda_{vN,j},\\
&|\lambda_{\omega N,j}|\leq\mu_s\lambda_{vN,j}\big\},
\end{aligned}
\label{eq:rolling}
\end{equation}
with coefficients $\mu_r,\mu_s$ (units of length), and $\mathcal{K}_c=\prod_j\mathcal{K}_{c,j}$.
The angular impulses are thus solved together with the forces in~\eqref{eq:NCP_ext}, and, extending \citet{AcaryBourrier2021} from rolling to spin, the De Saxc\'e term becomes
\begin{equation}
\Gamma_{vN,j}(\bm{\sigma}_{c,j})=\mu\|\bm{\sigma}_{vT,j}\|+\mu_r\|\bm{\sigma}_{\omega T,j}\|+\mu_s|\sigma_{\omega N,j}|,
\label{eq:desaxce_ext}
\end{equation}
where the components of $\bm{\sigma}_{c,j}$ are split as those of $\bm{\lambda}_{c,j}$.
Without rolling and spin resistance, \eqref{eq:NCP_ext} reduces to the Coulomb NCP~\eqref{eq:rw_NCP}; in either case, NCP-ADMM changes only in the projection onto $\mathcal{K}_{c,j}$.
Key details of the NCP-ADMM implementation are given in Appendix~\ref{app::NCP}.

\subsection{Contact Resolution II: ICF}
\label{sec::ICF}

For compliant contact, $\qd_{n+1}$ is the unique minimizer of the strongly convex problem \citep{Castro2023SAP,Castro2025ICF}
\begin{equation}
\begin{aligned}
\min_{\qd}\;&\frac{1}{2}\|\qd-\qdf\|_{\A}^2+\sum_{j}\ell_j(\J_{c,j}\qd)
\end{aligned}
\label{eq:ICF_opt}
\end{equation}
whose convex potentials $\ell_j$ have the contact impulses $\bm{\lambda}_{c,j}$ as negative gradients, so that its stationarity condition is~\eqref{eq:momentum}.

Writing the Hunt--Crossley or Kelvin--Voigt law~\eqref{eq:rw_compliant} as $f_N(\phi,v_N)$, the normal impulse is $\lambda_{vN}(v_N)=h\,f_N(\phi+hv_N,v_N)$, evaluated at the gap predicted at the end of the step.
Friction follows the lagged ICF,
\begin{equation}
\bm{\lambda}_{vT}(\bm{v}_T)=-\mu\,\bar{\lambda}_{vN}\,\frac{\bm{v}_T}{\sqrt{\|\bm{v}_T\|^2+\varepsilon_s^2}}
\label{eq:friction}
\end{equation}
where $\bar{\lambda}_{vN}=h\,f_N(\phi,v_{N,n})$ is computed separately at each witness point from the state $(\q_n,\qd_n)$ at the start of the step and held fixed throughout the contact solve.
Here $v_{N,n}$ is the normal component of $\J_c(\q_n)\qd_n$.
With this fixed magnitude, $\lambda_{vN}$ and $\bm{\lambda}_{vT}$ depend only on $v_N$ and $\bm{v}_T$, respectively, and are negative gradients of convex potentials.
New contacts use the same evaluation, with no impulse history or special initialization required.
For Hunt--Crossley, $\bar{\lambda}_{vN}$ vanishes at zero penetration, so friction can still lag the implicit normal response when contact develops within the step.

Following the same lagged model, we also include rolling and spin resistance~\eqref{eq:rolling} in~\eqref{eq:ICF_opt}, regularized as the friction~\eqref{eq:friction},
\begin{equation}
\bm{\lambda}_\omega=-\bar{\lambda}_{vN}\begin{bmatrix}\mu_r\,\bm{\omega}_T/\sqrt{\|\bm{\omega}_T\|^2+\varepsilon_\omega^2}\\ \mu_s\,\omega_N/\sqrt{\omega_N^2+\varepsilon_\omega^2}\end{bmatrix},
\label{eq:rolling_icf}
\end{equation}
with regularization $\varepsilon_\omega$.
The angular impulse $\bm{\lambda}_\omega$ then depends only on $\bm{\omega}_c$ and derives from a convex potential, so~\eqref{eq:ICF_opt} remains convex.

Problem~\eqref{eq:ICF_opt} is solved by Newton's method with an exact line search, warm-started from the solution of the previous step, with the SPD Hessian
\begin{equation}
\bm{H}=\A+\sum_{j}\J_{c,j}^T\bm{W}_{c,j}\J_{c,j},\qquad \bm{W}_{c,j}=-\frac{\partial\bm{\lambda}_{c,j}}{\partial\bm{\eta}_{c,j}},
\label{eq:hessian}
\end{equation}
where $\bm{W}_{c,j}=\mathrm{diag}(\bm{W}_{\omega,j},\bm{W}_{v,j})$ is block diagonal and positive semidefinite.
For soft robots, $\bm{H}$ can be severely ill-scaled due to the stiffness of the problem.
We therefore equilibrate $\bm{H}$ symmetrically by its diagonal before the Cholesky factorization, which restores accurate Newton steps without changing the solution.
Key details of the ICF implementation are given in Appendix~\ref{app::ICF}.

\section{Contact with Joint and Actuation Constraints}
\label{sec::constrained}

\begin{figure}[t]
\centering
\includegraphics{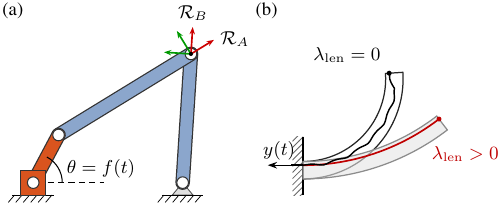}
\caption{Joint and actuation constraints. (a) Four-bar mechanism whose orange link is driven by a coordinate-controlled joint, $\theta=f(t)$. The loop is cut at a joint, where a closed-chain joint connects the frames $\mathcal{R}_A$ and $\mathcal{R}_B$ of the two links and constrains all their relative motions except the rotation about the joint axis. (b) Soft rod actuated by a length-controlled cable, taut (red) and slack (black).}
\label{fig:holonomic}
\end{figure}

Hybrid robots often include closed chains, joint limits, and coordinate-controlled joints, and soft rods are often actuated by cables (tendons), whose length is commanded by motors (Figure~\ref{fig:holonomic}).
The closures ($\mathrm{cl}$) are bilateral constraints, whereas the joint limits ($\mathrm{jl}$) and cables ($\mathrm{len}$) are unilateral, like the contacts; all are evaluated at $\q_n$ and enforced at the velocity level in the contact stage with the same approach as the contacts, as in rigid-body simulators \citep{Todorov2014,Carpentier2021}.
Their Jacobians, offsets, and impulses are stacked above the contact rows,
\begin{equation}
\J_\lambda=\begin{bmatrix}\J_{\mathrm{cl}}\\ \J_{\mathrm{jl}}\\ -\bm{B}_{\mathrm{len}}^T\\ \J_c\end{bmatrix},\quad
\bm{b}=\begin{bmatrix}\bm{b}_{\mathrm{cl}}\\ \bm{b}_{\mathrm{jl}}\\ -\bm{b}_{\mathrm{len}}\\ \bm{b}_c\end{bmatrix},\quad
\bm{\lambda}=\begin{bmatrix}\bm{\lambda}_{\mathrm{cl}}\\ \bm{\lambda}_{\mathrm{jl}}\\ \bm{\lambda}_{\mathrm{len}}\\ \bm{\lambda}_c\end{bmatrix},
\label{eq:J_stack}
\end{equation}
and the contact correction~\eqref{eq:momentum} becomes
\begin{equation}
\A\,(\qd_{n+1}-\qdf)=\J_\lambda^T\bm{\lambda},\qquad \bm{\sigma}=\J_\lambda\qd_{n+1}-\bm{b},
\label{eq:momentum_all}
\end{equation}
where $\J_\lambda$ is the Jacobian of all constraint rows, including contacts, and $\bm{\sigma}$ their velocities shifted by the offsets, as $\bm{\sigma}_c$ in Section~\ref{sec::complementarity}.
Each block of rows has its own law: $\bm{\sigma}_{\mathrm{cl}}=\bm{0}$ with unbounded $\bm{\lambda}_{\mathrm{cl}}$ for the closures; $0\leq\lambda\perp\sigma\geq0$ row by row for the joint limits and cables, like Signorini's condition; and the cone complementarity~\eqref{eq:rw_cone} for the contacts.
Both solvers extend directly.
In NCP-ADMM, substituting~\eqref{eq:momentum_all} turns the NCP~\eqref{eq:NCP_ext} into a mixed complementarity problem (MCP) in $\bm{\lambda}$, solved by the same ADMM iterations with a projection that leaves the closure impulses unchanged and clips the joint-limit and cable impulses at zero (Appendix~\ref{app::NCP_problem}).
In ICF, the closures enter~\eqref{eq:ICF_opt} as near-rigid compliant terms and the joint limits and cables as one-sided ones, with compliances that need no tuning \citep{Castro2023SAP}, so the problem remains strongly convex (Appendix~\ref{app::ICF_problem}).

The rows of each constraint are derived in Sections~\ref{sec::closed_chain}--\ref{sec::cables}, and Section~\ref{sec::prescribed} reduces the problem to the unknown coordinates of coordinate-controlled joints.
Algorithm~\ref{alg:step_constrained} summarizes a simulation step with all these constraints.

\subsection{Closed Chains}
\label{sec::closed_chain}

A closed-chain joint (loop closure) $b$ connects frames $A$ and $B$ of the kinematic tree (Figure~\ref{fig:holonomic}a) and constrains the directions of their relative motion spanned by the constant basis $\bm{\Phi}_{\perp,b}$ \citep{Armanini_TRO2021}.
As for contact~\eqref{eq:Jc}, the motion of $B$ is expressed relative to $A$ in the frame of $A$.
With the poses $\bm{g}_{A,b}$ and $\bm{g}_{B,b}$ and Jacobians $\J_{A,b}$ and $\J_{B,b}$ of the two frames, and $\bm{g}_{AB,b}=\bm{g}_{A,b}^{-1}\bm{g}_{B,b}$, stacking all $n_{\mathrm{cl}}$ closed-chain joints gives the closure Jacobian $\J_{\mathrm{cl}}\in\mathbb{R}^{m\times n_{\mathrm{dof}}}$ and residual $\bm{e}\in\mathbb{R}^m$,
\begin{equation}
\begin{aligned}
\J_{\mathrm{cl}}&=\mathop{\big\|}_{b=1}^{n_{\mathrm{cl}}}\bm{\Phi}_{\perp,b}^T\big(\mathrm{Ad}_{\bm{g}_{AB,b}}\J_{B,b}-\J_{A,b}\big),\\
\bm{e}&=\mathop{\big\|}_{b=1}^{n_{\mathrm{cl}}}\bm{\Phi}_{\perp,b}^T\log\big(\bm{g}_{AB,b}\big)^\vee,
\end{aligned}
\label{eq:cl_constraint}
\end{equation}
where $\|$ denotes vertical concatenation and $\log(\cdot)^\vee$ maps $SE(3)$ to $\mathbb{R}^6$~\eqref{eq:logSE3}.
At the velocity level, the closures read
\begin{equation}
\J_{\mathrm{cl}}\,\qd_{n+1}=\bm{b}_{\mathrm{cl}},\qquad \bm{b}_{\mathrm{cl}}=-\frac{1}{T_B}\,\bm{e}(\q_n),
\label{eq:vel_constraint}
\end{equation}
where the Baumgarte term \citep{Baumgarte_CMAE1972} corrects the position drift with the time constant $T_B\geq h$, so that a step does not overcorrect.

\subsection{Joint Limits}
\label{sec::joint_limits}

Joint limits $q_{\min}\leq q\leq q_{\max}$ on a coordinate $q$ of a rigid joint are unilateral constraints of Signorini type.
With $q_{n+1}=q_n+h\dot{q}_{n+1}$, they read at the lower and upper bounds
\begin{equation}
\begin{gathered}
0\leq\lambda_{\mathrm{jl}}\perp\dot{q}_{n+1}-\frac{q_{\min}-q_n}{h}\geq0,\\
0\leq\lambda_{\mathrm{jl}}\perp\frac{q_{\max}-q_n}{h}-\dot{q}_{n+1}\geq0,
\end{gathered}
\label{eq:joint_limit}
\end{equation}
so that $q_{n+1}$ stays within the limits.
The row of the nearer bound is added when the joint approaches it, giving a row of $\J_{\mathrm{jl}}$ with $\pm1$ in the column of $q$ and the corresponding offset in $\bm{b}_{\mathrm{jl}}$.

\subsection{Length-Controlled Cables}
\label{sec::cables}

The length of cable $a$, routed at $\bm{d}_a(X)$ along the rods $i$ it crosses, is
\begin{equation}
l_a(\q)=\sum_i\int_0^{L_i}\big\|\bm{p}+\widetilde{\bm{k}}\bm{d}_a+\bm{d}_a'\big\|\,dX,
\label{eq:cable_length}
\end{equation}
where the integrand is the norm of the tangent of the cable path, whose unit vector is $\hat{\bm{t}}_a$ in~\eqref{eq:actuation}.
Its Jacobian is $\partial l_a/\partial\q=\bm{B}_a^T$ \citep{Renda2022IK}, where $\bm{B}_a$ is the $a$-th column of the actuation matrix~\eqref{eq:actuation}.
Cables are often driven by position-controlled motors, which prescribe the displacement $y_a(t)=l_a(\q_0)-l_a(\q)$, i.e., the length reeled in from a reference configuration $\q_0$, typically $\q_0=\bm{0}$, rather than the tension.
This command could be enforced at the velocity level as a bilateral constraint, like the closures~\eqref{eq:vel_constraint}.
A cable can only pull, however, and goes slack when the robot makes its routing path shorter than the commanded length $l_a(\q_0)-y_a(t)$, for instance under contact (Figure~\ref{fig:holonomic}b).
The constraint $l_a(\q_{n+1})\leq l_a(\q_0)-y_a(t_{n+1})$ is therefore unilateral, like the joint limits, and, linearized at $\q_n$, it reads
\begin{equation}
\begin{gathered}
0\leq\lambda_{\mathrm{len},a}\perp b_{\mathrm{len},a}-\bm{B}_a^T\qd_{n+1}\geq0,\\
b_{\mathrm{len},a}=\frac{l_a(\q_0)-y_a(t_{n+1})-l_a(\q_n)}{h},
\end{gathered}
\label{eq:cable}
\end{equation}
where the impulse $\lambda_{\mathrm{len},a}$ gives the input of cable $a$, now unknown, as $-\lambda_{\mathrm{len},a}/h$, i.e., a tension $\lambda_{\mathrm{len},a}/h$.
This condition is analogous to Signorini's condition at the velocity level (Section~\ref{sec::complementarity}): the cable either is taut, with a nonnegative tension and its commanded length, or slack, with zero tension and a shorter path.
Stacking the columns $\bm{B}_a$ of the length-controlled cables in $\bm{B}_{\mathrm{len}}$, with $\bm{b}_{\mathrm{len}}$ and $\bm{\lambda}_{\mathrm{len}}$, gives the cable rows of~\eqref{eq:J_stack}.

\subsection{Coordinate-Controlled Joints}
\label{sec::prescribed}

A rigid joint can be actuated by prescribing its coordinates, as in position- or velocity-controlled robot joints (Figure~\ref{fig:holonomic}a).
With $\q=(\q_k,\q_u)$ split into $n_k$ known and $n_{\mathrm{dof}}-n_k$ unknown coordinates (subscripts $k$ and $u$), a position command $\q_k=\bm{f}(t)$ sets $\qd_{k,n+1}=(\bm{f}(t_{n+1})-\q_{k,n})/h$, so that $\q_{k,n+1}=\bm{f}(t_{n+1})$ without drift, and a velocity command $\qd_k=\bm{f}(t)$ sets $\qd_{k,n+1}=\bm{f}(t_{n+1})$.
The inputs $\bm{u}_u$ of these joints become unknown and act only on the known coordinates, whereas the inputs $\bm{u}_k$ of the other actuators, except the length-controlled cables, remain known.
With $\qd_{k,n+1}$ fixed by the command, both the free step and the correction reduce to the unknown coordinates.
The free step solves the unknown rows of~\eqref{eq:free},
\begin{equation}
\A_{uu}\,\qdf_u=\bm{\zeta}_u-\A_{uk}\,\qd_{k,n+1},
\label{eq:free_u}
\end{equation}
where $\A_{uu}$ and $\A_{uk}$ are blocks of $\A$ and $\bm{\zeta}$ is the right-hand side of~\eqref{eq:free} with the known inputs only.
The correction~\eqref{eq:momentum_all} becomes
\begin{equation}
\begin{aligned}
\A_{uu}\big(\qd_{u,n+1}-\qdf_u\big)&=\J_{\lambda,u}^T\bm{\lambda},\\
\bm{\sigma}&=\J_{\lambda,u}\qd_{u,n+1}+\J_{\lambda,k}\qd_{k,n+1}-\bm{b},
\end{aligned}
\label{eq:momentum_u}
\end{equation}
where $\J_{\lambda,u}$ and $\J_{\lambda,k}$ are the columns of $\J_\lambda$ of the unknown and known coordinates, so that the known velocities enter $\bm{\sigma}$ as a bias.
Both solvers thus act on $\qd_u$ with $\A_{uu}$ and $\J_{\lambda,u}$ (Appendices~\ref{app::NCP_problem} and~\ref{app::ICF_problem}), and the commands are satisfied exactly, since $\qd_k$ is never updated.
The unknown inputs then follow from the known rows of the full step,
\begin{equation}
h\bm{B}_{ku}\bm{u}_u=\A_{k\cdot}\qd_{n+1}-\bm{\zeta}_k-\J_{\lambda,k}^T\bm{\lambda},
\label{eq:u_u}
\end{equation}
where $\A_{k\cdot}$ are the known rows of $\A$ and $\bm{B}_{ku}\in\mathbb{R}^{n_k\times n_k}$ the known rows of the columns of $\bm{B}$ associated with $\bm{u}_u$.

\begin{algorithm}[t]
\caption{Contact-implicit time step with joint and actuation constraints}
\label{alg:step_constrained}
\KwIn{$(\q_n,\qd_n)$, known inputs $\bm{u}_k$, commanded $\q_k$ or $\qd_k$, step $h$}
\KwOut{$(\q_{n+1},\qd_{n+1})$, impulses $\bm{\lambda}$~\eqref{eq:J_stack}, unknown inputs $\bm{u}_u$}
Forward and backward passes at $(\q_n,\qd_n)$ as in Algorithm~\ref{alg:step}, with actuation $\bm{B}\bm{u}_k$\;
Free step on the unknown coordinates: $\qdf_u$ by~\eqref{eq:free_u}, with $\qd_{k,n+1}$ from the command\;
Constraint rows at $\q_n$: closures by~\eqref{eq:cl_constraint} and~\eqref{eq:vel_constraint}, joint limits near a bound by~\eqref{eq:joint_limit}, and cables by~\eqref{eq:cable}\;
Collision detection at $\q_n$ (Algorithm~\ref{alg:collision})\;
Stacking~\eqref{eq:J_stack} and reduction to the unknown coordinates: $\A_{uu}$, $\J_{\lambda,u}$, and the bias $\J_{\lambda,k}\qd_{k,n+1}$\;
Contact and constraints: $\qd_{u,n+1}$ and $\bm{\lambda}$ by ADMM on the MCP~\eqref{eq:MCP} or ICF~\eqref{eq:ICF_full}\;
Unknown inputs $\bm{u}_u$ by~\eqref{eq:u_u} (optional)\;
Update $\q_{n+1}=\q_n+h\,\qd_{n+1}$, with $\qd_{n+1}=(\qd_{k,n+1},\qd_{u,n+1})$\;
\end{algorithm}

\section{Numerical Study}
\label{sec::verification}

\begin{figure}[t]
\centering
\includegraphics[width=0.9\columnwidth]{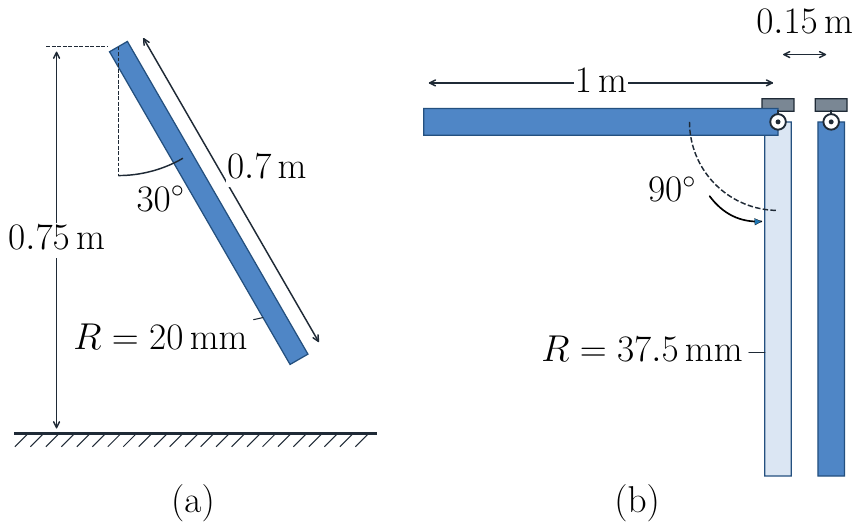}
\caption{Initial configurations of the planar tests: (a) soft rod dropped on the ground; (b) colliding soft pendulums, the left one released from the horizontal (its reference position is shown light). $R$: radius.}
\label{fig:schematics_2d}
\end{figure}

\begin{figure*}[t]
\centering
\includegraphics[width=\textwidth]{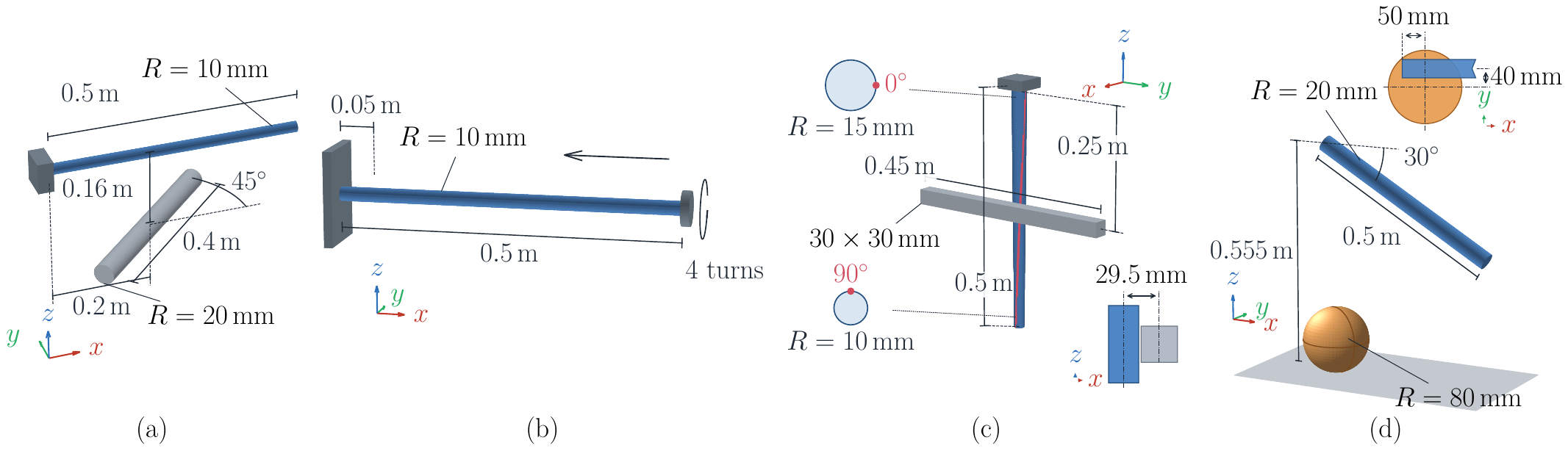}
\caption{Initial configurations of the 3D tests: (a) soft cantilever falling on a horizontal rigid cylinder turned about the vertical; (b) soft rod clamped at one end, with its other end twisted by four turns by a revolute joint and then moved toward the clamp by a prismatic joint; (c) tendon-driven continuum robot (TDCR) grasping a square bar, with insets showing the base and tip cross-sections (tendon in red, at $0^\circ$ and $90^\circ$ from the local $y$ axis) and a side view of the rod--bar offset; (d) soft rod dropped on a rigid ball resting on the ground, with an inset top view of the rod--ball offset. $R$: radius.}
\label{fig:schematics_3d}
\end{figure*}

We evaluate the method on six numerical tests covering both planar and 3D scenarios (Figures~\ref{fig:schematics_2d} and~\ref{fig:schematics_3d}).
The tests cover impacts, contact between soft bodies, self-contact, sustained frictional contact during grasping, and rolling and spin resistance.
All rods share the same mechanical properties: Young's modulus $E=5\times10^5$~Pa, Poisson's ratio $\nu=0.49$, density $\rho=1000$~kg/m$^3$, and dynamic viscosity $\upsilon=2000$~Pa$\cdot$s; contacts with friction use the friction coefficient $\mu=0.5$, and rolling and spin resistance are disabled, except in Section~\ref{sec::rolling}.
Each test is simulated in SoRoSim++ with both NCP-ADMM and ICF, using a time step of $h=1$~ms and a global Legendre polynomial basis for the strains, in which order $O$ gives $O+1$ modes per active strain.
All rods have circular cross-sections, so their proxies (Section~\ref{sec::LCD}) are cylinders, except for the tapered tendon-driven continuum robot (TDCR) of Section~\ref{sec::tdcr}, whose proxies are truncated cones.
NCP-ADMM treats contact as rigid, whereas ICF uses the Kelvin--Voigt law~\eqref{eq:rw_compliant}, whose stiffness $k$ and damping $c$ are tuned in each test against the NCP-ADMM results, so that ICF follows the same motion with small penetration.
Unless stated otherwise, the regularizations in~\eqref{eq:friction} and~\eqref{eq:rolling_icf} are $\varepsilon_s=10^{-4}$~m/s and $\varepsilon_\omega=10^{-3}$~rad/s.

The first four tests are also compared with PyElastica~1.0.0 \citep{Gazzola_RSOS2018,Naughton_RAL_2021}, run with Numba~0.68.1, in accuracy and computational cost; the last two rely on tendon actuation and on rolling and spin resistance, which PyElastica does not natively provide.
PyElastica discretizes the rod into $n_e$ straight elements, integrates it explicitly with a small time step, $h=10~\mu$s, and models contact between element-level primitives (capsules and spheres) by penalty forces with regularized friction.
Its built-in dampers act on the nodal velocities and thus also damp rigid motion, so, to isolate the effect of contact, we apply to its strain rates the cross-sectional damping $\bm{\Sigma}_{D,i}$ of~\eqref{eq:D} used in SoRoSim++.
To compare cost at equal accuracy, each simulator uses its coarsest discretization (lowest strain-basis order for SoRoSim++, fewest elements for PyElastica) whose centerline stays within 1\% of $L$ (peak RMS over time) of its own finest stable discretization at the same time step.
Table~\ref{tab:comparison} lists the chosen discretizations with the mismatch and the real-time factor of each simulator, all measured on a single core of a PC with a 13th Gen Intel Core i9-13900HX (2.20~GHz) and 64~GB RAM, with multithreading disabled in every simulator.
The mismatch is reported as a peak over time.
We emphasize, however, that a fully fair comparison is not possible: beyond the shared material and damping, the two tools differ in discretization, time integration, contact model, and programming language (C++ versus Python accelerated by Numba), and they target different uses.

For each test, Appendix~\ref{app::convergence} details the choice of discretization, Appendix~\ref{app::mismatch} gives the time history of the mismatch, and Appendix~\ref{app::timing} lists the model size and breaks down the cost per step of SoRoSim++.
The dynamic motion of each test and the comparison between simulators are best seen in the Supplemental Video.

\subsection{Soft Rod Dropped on the Ground}
\label{sec::rod_drop}

A free soft rod is released tilted from the vertical and falls on the ground with friction and zero restitution (Figure~\ref{fig:schematics_2d}a).
The motion is restricted to the vertical plane, with bending, stretch, and shear active and a floating base with three planar coordinates.
ICF uses $k=3\times10^5$~N/m and $c=100$~N$\cdot$s/m.
As SoRoSim++ and PyElastica differ noticeably in this test, we also simulate it with the 3D FEM framework SOFA~v26.06 \citep{Faure_2012} as an independent reference, using corotational hexahedral elements, $h=1$~ms, and stiffness-proportional Rayleigh damping with coefficient $2(1+\nu)\upsilon/E=11.9$~ms, which matches the Kelvin--Voigt damping of the rods.

The rod lands on its lower end, bends as its upper part keeps falling, and comes to rest flat on the ground (Figure~\ref{fig:planar}a).
NCP-ADMM and ICF agree within 4.0\% of $L$, and stay within 1.2\% and 5.0\% of SOFA.
PyElastica deviates by 12\% of $L$: after impact, its free end folds back and a bulge travels along the rod before it settles (Figure~\ref{fig:planar}a, $t=0.25$--$0.5$~s).
This deviation persists at every PyElastica resolution, which points to its contact model rather than its discretization.
With 24 DoF, NCP-ADMM runs 5.2 times faster than real time, about 17 times faster than PyElastica and four orders of magnitude faster than SOFA, while ICF runs 12.3 times faster than real time, 2.4 times as fast as NCP-ADMM (Table~\ref{tab:comparison}).

\subsection{Colliding Soft Pendulums}
\label{sec::pendulums}

Two soft rods hang from passive revolute joints, so that one diameter of clearance separates them when vertical (Figure~\ref{fig:schematics_2d}b).
The left rod is released from the horizontal with the right rod at rest, and contact is frictionless with a unit coefficient of restitution.
Bending, stretch, and shear are active in each rod, and ICF uses $k=10^6$~N/m and $c=0$.

\begin{figure*}[t]
\centering
\includegraphics[width=\textwidth]{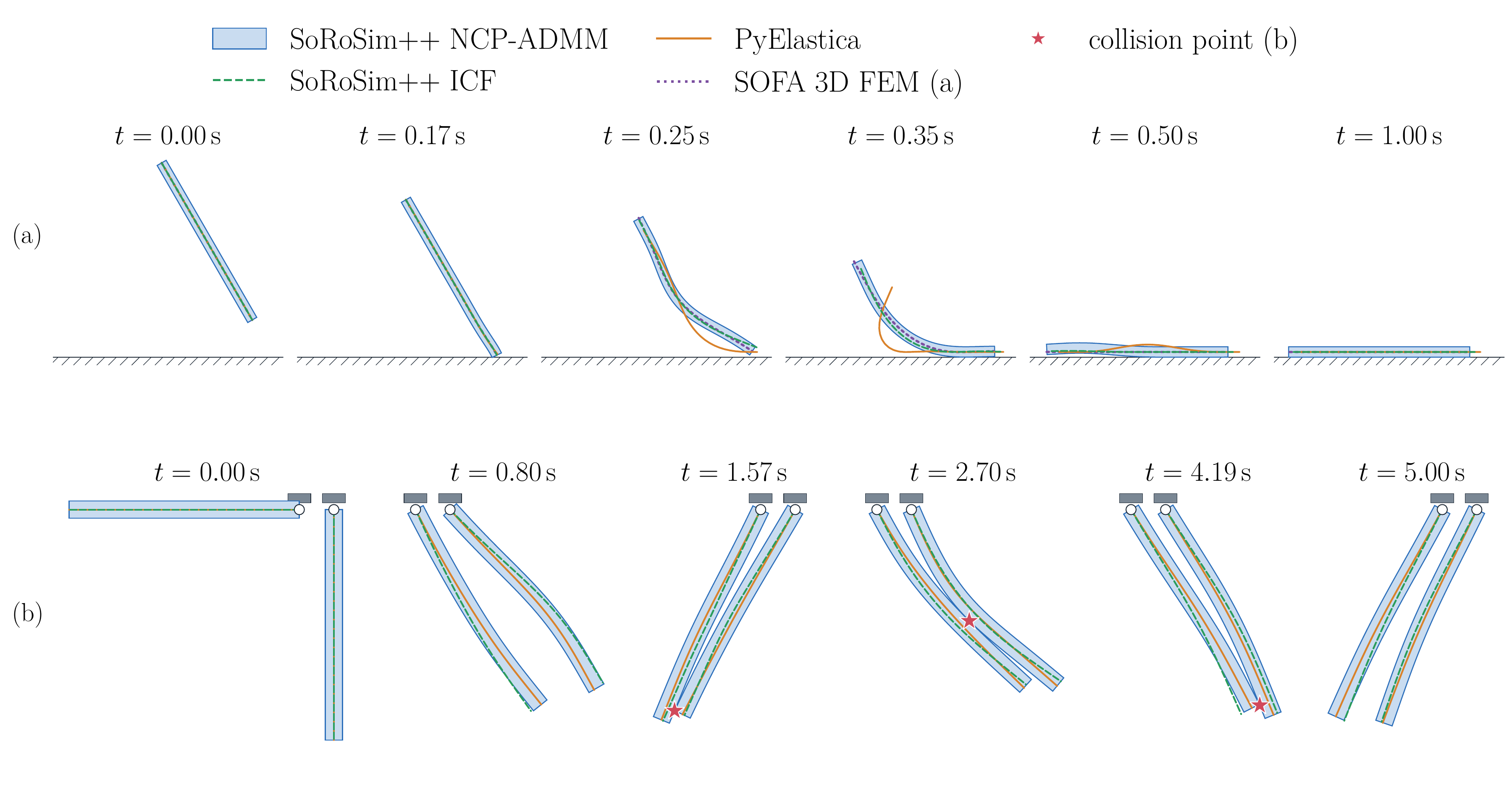}
\caption{Snapshots of the planar tests: (a) soft rod dropped on the ground and (b) colliding soft pendulums, with stars marking the collision points. The rod is drawn from the NCP-ADMM solution, and the other simulators by their centerlines; SOFA is run for (a) only.}
\label{fig:planar}
\end{figure*}

The left rod strikes the right one as it swings through the vertical and sets it in motion, and the two then collide repeatedly as they swing, both bending at each impact (Figure~\ref{fig:planar}b).
NCP-ADMM, ICF, and PyElastica agree within 3.2\% of $L$ over the whole run.
With 68 DoF against 908 for PyElastica, NCP-ADMM runs 8.1 times faster than real time and about 250 times faster than PyElastica, and ICF has a similar cost (Table~\ref{tab:comparison}).

\subsection{Soft Cantilever Falling on a Rigid Cylinder}
\label{sec::cantilever}

A soft cantilever, clamped and initially straight and horizontal, falls under gravity on a fixed horizontal cylinder whose axis is turned about the vertical (Figure~\ref{fig:schematics_3d}a).
All six strains are active, contact has zero restitution, and ICF uses $k=10^5$~N/m and $c=30$~N$\cdot$s/m.

\begin{figure*}[t]
\centering
\includegraphics[width=\textwidth]{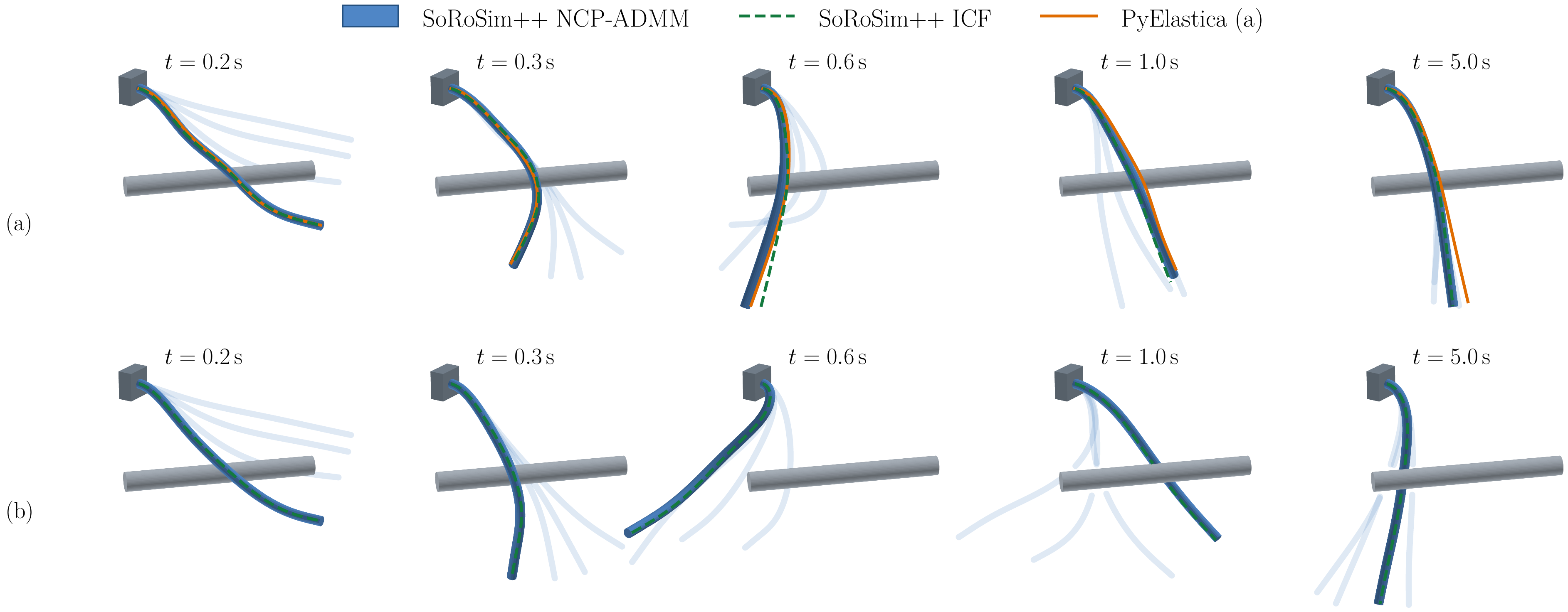}
\caption{Snapshots of the soft cantilever falling on a rigid cylinder (a) with and (b) without friction, with the motion of the preceding instants shown light. The rod is drawn from the NCP-ADMM solution, and ICF and PyElastica by their centerlines; PyElastica is run for (a) only.}
\label{fig:cantilever}
\end{figure*}

The rod lands across the cylinder, bends and twists around it, and comes to rest draped over it (Figure~\ref{fig:cantilever}a).
NCP-ADMM and ICF agree within 3.3\% of $L$, and PyElastica within 5.4\%.
With 54 DoF against 177 for PyElastica, NCP-ADMM runs 9.6 times faster than real time and about 55 times faster than PyElastica, and ICF has a similar cost (Table~\ref{tab:comparison}).

To examine how the solvers handle frictionless sliding, we also run the test without friction (Figure~\ref{fig:cantilever}b).
The rod then slips over the cylinder to its rear side, swings below the clamp, and settles hanging behind the cylinder.
NCP-ADMM and ICF agree within 1.0\% of $L$.

\subsection{Self-Contact of a Twisted Soft Rod}
\label{sec::self_contact}

A soft rod is clamped at one end, and its other end is driven about and along the initial rod axis by coordinate-controlled revolute and prismatic joints (Figure~\ref{fig:schematics_3d}b).
These joints are welded to the rod tip by a closed-chain joint, so the test combines coordinate-controlled joints and a closed chain (Section~\ref{sec::constrained}) with contact.
The revolute joint twists the rod by four turns over 2~s, and the prismatic joint then brings its ends together over the next 3~s, both motions ramped smoothly and then held until $t=8$~s.
All six strains are active, contact is restricted to frictionless self-contact, and ICF uses $k=10^5$~N/m and $c=0$.

\begin{figure*}[t]
\centering
\includegraphics[width=\textwidth]{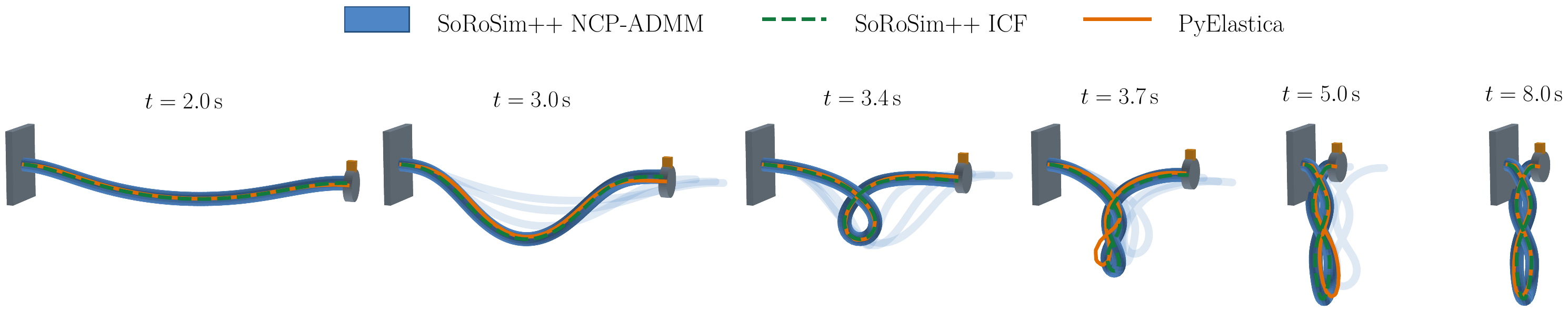}
\caption{Snapshots of the twisted soft rod coiling into a plectoneme under frictionless self-contact, with the motion of the preceding instants shown light. The rod is drawn from the NCP-ADMM solution, and ICF and PyElastica by their centerlines.}
\label{fig:self_contact}
\end{figure*}

The twisted rod stays nearly straight until its ends start to approach, then buckles out of its axis, and a loop forms and snaps into self-contact at about $t=3.4$~s (Figure~\ref{fig:self_contact}).
As the ends come together, the loop wraps around itself into a plectoneme, which holds its shape until the end of the run.
The three simulators detect the first self-contact within 0.04~s of one another, and all end with the same integrated twist of 1.53--1.57 turns, the remainder of the four imposed turns being converted into writhe.
NCP-ADMM and ICF agree within 0.7\% of $L$, and PyElastica within 5.4\%, its largest difference occurring as the plectoneme wraps (Figure~\ref{fig:mismatch_time}d).
With 104 DoF against 177 for PyElastica, NCP-ADMM runs 2.4 times faster than real time and about 22 times faster than PyElastica, while ICF runs 2.7 times faster than real time (Table~\ref{tab:comparison}).

\subsection{Tendon-Driven Continuum Robot Grasping a Bar}
\label{sec::tdcr}

A hanging TDCR with a tapered cross-section is actuated by a single tendon routed on its surface along a quarter helical turn, from $(0,15,0)$~mm on the local $y$ axis at the base to $(0,0,10)$~mm on the local $z$ axis at the tip, so that its bending plane rotates along the rod (Figure~\ref{fig:schematics_3d}c).
A fixed horizontal bar of square cross-section is placed beside it at mid-height.
The tendon is length-controlled as a unilateral constraint (Section~\ref{sec::cables}): its displacement $y(t)$ is ramped smoothly from 0 to 0.1~m over 0.5~s and then held, and its tension is solved with the motion.
All six strains are active, contact is frictional, and ICF uses $k=3\times10^5$~N/m and $c=30$~N$\cdot$s/m.

\begin{figure*}[t]
\centering
\includegraphics[width=\textwidth]{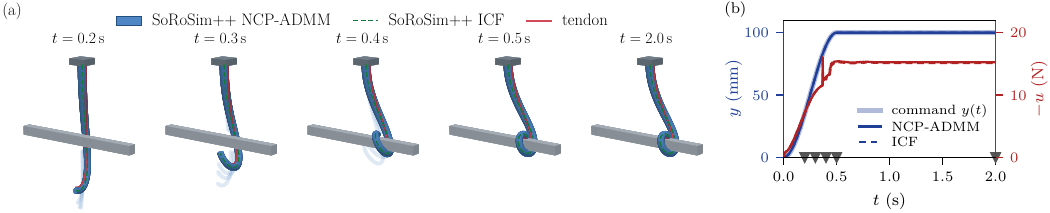}
\caption{TDCR grasping a square bar. (a) Snapshots, with the motion of the preceding instants shown light; the rod is drawn from the NCP-ADMM solution, ICF by its centerline, and the tendon in red. (b) Commanded and achieved tendon displacement $y$ (left axis) and solved tension $-u$ (right axis), for NCP-ADMM (solid) and ICF (dashed); the markers give the times of the snapshots, and the jump in tension at $t\approx0.37$~s is the impact of the tip on the bar.}
\label{fig:tdcr}
\end{figure*}

As the tendon is reeled in, the slender distal part curls first, below the bar, and the rotation of the bending plane along the rod swings the tip around the bar (Figure~\ref{fig:tdcr}).
The tip then wraps over the bar and coils around it by $t=0.5$~s, in contact with both its faces and its edges, and the grasp holds at the commanded length until the end of the run, with a tendon tension of about 15~N.
Both solvers track the commanded displacement within 0.05~mm, agree within 0.4\% of $L$, and run 7.6 and 7.8 times faster than real time with 36 DoF (Table~\ref{tab:comparison}).

\subsection{Frictional Moments}
\label{sec::rolling}

Point contact with Coulomb friction resists sliding but not rolling or spinning, so a body set rolling on a surface would never stop; this test evaluates the rolling and spin resistance introduced in Sections~\ref{sec::NCP} and~\ref{sec::ICF}.
A free soft rod is released inclined above a rigid ball resting on the ground, with its axis offset sideways from the ball's center (Figure~\ref{fig:schematics_3d}d).
All six strains are active, the rod and the ball have floating bases, and contact is frictional with zero restitution.
ICF uses $k=3\times10^5$~N/m and $c=0$, with $\varepsilon_s=0.05$~m/s.
The test is run with rolling and spin resistance, $\mu_r=\mu_s=2$~mm in~\eqref{eq:rolling}, and without, $\mu_r=\mu_s=0$.

\begin{figure*}[t]
\centering
\includegraphics[width=\textwidth]{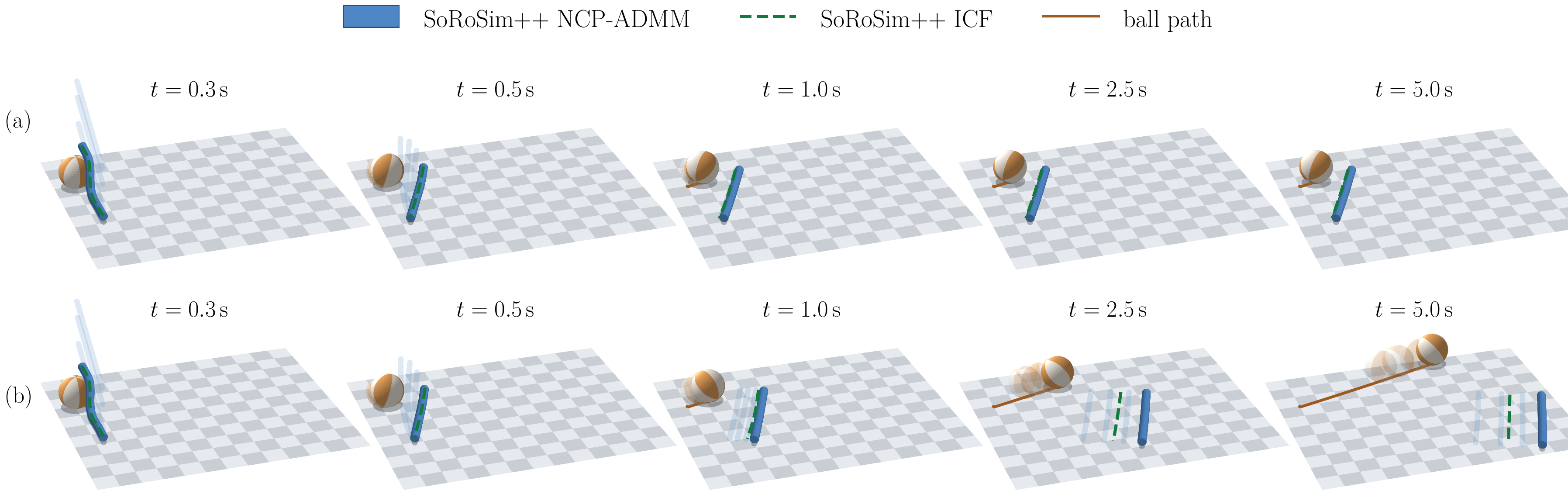}
\caption{Snapshots of the soft rod dropped on a rigid ball (a) with and (b) without rolling and spin resistance, with the motion of the preceding instants shown light and the path of the ball center in brown. The rod is drawn from the NCP-ADMM solution, ICF by its centerline, and the ball from NCP-ADMM.}
\label{fig:rolling}
\end{figure*}

In both cases, the rod slides across the top of the ball off-center, which spins the ball about the vertical at up to 4.4~rad/s and pushes it sideways so that it rolls, and the rod then lands and rolls on the ground (Figure~\ref{fig:rolling}).
With resistance, the rolling and spin moments bring both bodies to rest, the rod after about 0.8~s and the ball after 1.3~s, within 0.1~m of its start (Figure~\ref{fig:rolling}a).
NCP-ADMM and ICF agree within 3.7\% of $L$ for the rod and 1.3\% for the ball, and run 3.5 and 5.7 times faster than real time (Table~\ref{tab:comparison}).
Without resistance, the ball still spins at 4.4~rad/s and rolls at 0.18~m/s after 5~s, and the rod keeps rolling at about 0.14~m/s (Figure~\ref{fig:rolling}b).
This undamped rolling is sensitive to small differences, so the paths of the rod in NCP-ADMM and ICF drift apart over time, while their motions remain qualitatively the same.

\begin{table*}[t]
\small\sf\centering
\caption{Discretization of each simulator, with the section number and simulated duration of each test: Legendre order $O$, computational points $n_p$, and collision points $\tilde{n}_p$ (per rod) for SoRoSim++ (NCP-ADMM and ICF), elements $n_e$ per rod for PyElastica, and hexahedral mesh nodes (along the rod $\times$ over the cross-section) for SOFA. Mismatch: peak over time of the RMS centerline difference from NCP-ADMM, in \% of $L$. RTF: real-time factor, the simulated duration divided by the wall-clock time of the time stepping (RTF $>1$ is faster than real time). $^\dagger$Discretization not converged within 1\% before PyElastica becomes unstable at $h=10~\mu$s (Appendix~\ref{app::convergence}).}
\label{tab:comparison}
\begin{tabular}{llcccc}
\toprule
Test & Simulator & Discretization & DoF & Mismatch (\%) & RTF \\
\midrule
\ref{sec::rod_drop} Rod drop (1~s) & SOFA & $51\times7\times7$ nodes & 7497 & 1.2 & 0.00032 \\
 & PyElastica & $n_e=33$ & 201 & 12.2 & 0.31 \\
 & NCP-ADMM & \multirow{2}{*}{$O=6$, $n_p=10$, $\tilde{n}_p=32$} & \multirow{2}{*}{24} & -- & 5.2 \\
 & ICF &  & & 4.0 & 12.3 \\
\midrule
\ref{sec::pendulums} Pendulums (5~s) & PyElastica & $n_e=76$ & 908 & 1.4 & 0.032 \\
 & NCP-ADMM & \multirow{2}{*}{$O=10$, $n_p=14$, $\tilde{n}_p=48$} & \multirow{2}{*}{68} & -- & 8.1 \\
 & ICF &  & & 3.2 & 7.7 \\
\midrule
\ref{sec::cantilever} Cantilever (5~s) & PyElastica & $n_e=30^\dagger$ & 177 & 5.4 & 0.17 \\
 & NCP-ADMM & \multirow{2}{*}{$O=8$, $n_p=12$, $\tilde{n}_p=64$} & \multirow{2}{*}{54} & -- & 9.6 \\
 & ICF &  & & 3.3 & 9.4 \\
\midrule
\ref{sec::self_contact} Self-contact (8~s) & PyElastica & $n_e=31^\dagger$ & 177 & 5.4 & 0.11 \\
 & NCP-ADMM & \multirow{2}{*}{$O=16$, $n_p=20$, $\tilde{n}_p=36$} & \multirow{2}{*}{104} & -- & 2.4 \\
 & ICF &  & & 0.7 & 2.7 \\
\midrule
\ref{sec::tdcr} TDCR (2~s) & NCP-ADMM & \multirow{2}{*}{$O=5$, $n_p=9$, $\tilde{n}_p=128$} & \multirow{2}{*}{36} & -- & 7.6 \\
 & ICF &  & & 0.4 & 7.8 \\
\midrule
\ref{sec::rolling} Frictional moments (5~s) & NCP-ADMM & \multirow{2}{*}{$O=7$, $n_p=11$, $\tilde{n}_p=16$} & \multirow{2}{*}{60} & -- & 3.5 \\
 & ICF &  & & 3.7 & 5.7 \\
\bottomrule
\end{tabular}
\end{table*}

\section{Applications}
\label{sec::applications}

\begin{figure*}[t]
\centering
\includegraphics[width=\textwidth]{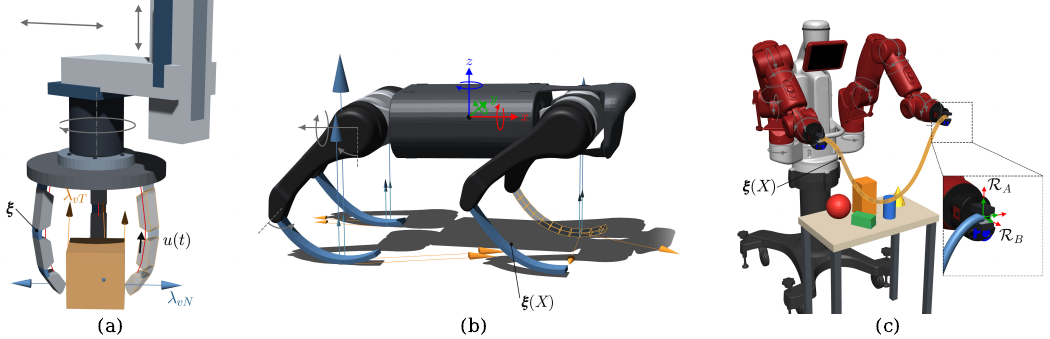}
\caption{Free-body diagrams of the hybrid soft-rigid systems. Gray symbols mark the coordinate-controlled joints, $\q_k=\bm{f}(t)$; $\bm{\xi}$ is the strain of the soft bodies, the blue and orange arrows are the normal and friction impulses $\lambda_{vN}$ and $\bm{\lambda}_{vT}$, and representative collision proxies are shown in orange. (a) Hybrid soft-rigid gripper on a gantry with two prismatic joints and a revolute wrist; the tendon pulled by the input $u(t)$ is drawn in red. (b) Soft-legged quadruped with a floating trunk and three joints per leg. (c) Dual-arm robot holding a DLO; the inset shows the closed-chain joint between the left gripper frame $\mathcal{R}_A$ and the rod's tip frame $\mathcal{R}_B$.}
\label{fig:app_fbd}
\end{figure*}

This section demonstrates the capabilities of the method on three hybrid soft-rigid robots: a gripper, a quadruped with flexible legs, and a dual-arm robot manipulating a deformable linear object (DLO).
Each combines soft and rigid bodies in contact with the constraints of Section~\ref{sec::constrained}.
All are forward-dynamics simulations, using either contact solver, in which the joints follow prescribed trajectories.
Figure~\ref{fig:app_fbd} shows the free-body diagrams, and Figure~\ref{fig:app_snapshots} shows snapshots of the simulations; the motions are best seen in the Supplemental Video.

\begin{figure*}[t]
\centering
\includegraphics[width=\textwidth]{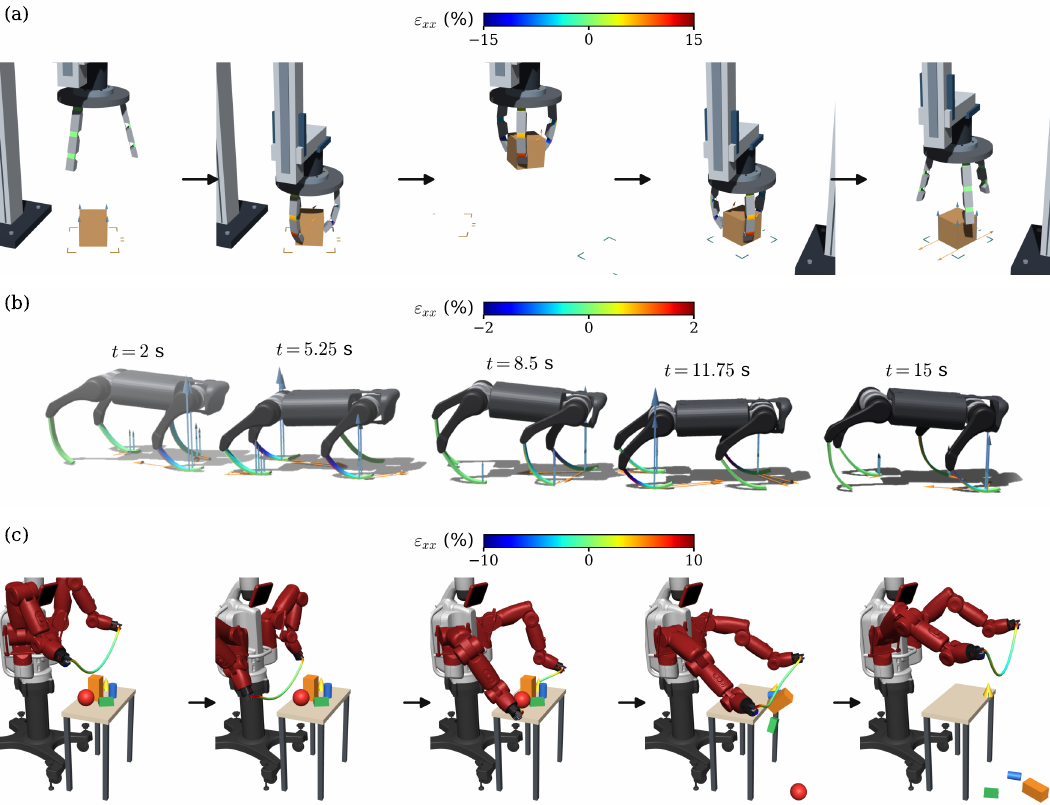}
\caption{Snapshots of the applications, from left to right: (a) the hybrid soft-rigid gripper picking, carrying and turning, and placing a box; (b) the soft-legged quadruped trotting, shown every $3.25$\,s from $t=2$\,s to $15$\,s; and (c) the dual-arm robot sweeping objects off a table with a DLO. The soft bodies are colored by their axial strain $\varepsilon_{xx}$.}
\label{fig:app_snapshots}
\end{figure*}

\subsection{Hybrid Soft-Rigid Gripper}
\label{sec::gripper}

Soft-rigid grippers join rigid phalanges with compliant joints, so that a single tendon closes the fingers and lets them conform to the object~\citep{Hussain2020b}.
We consider a three-finger gripper of this type mounted on a gantry (Figure~\ref{fig:app_fbd}a).
Each finger has three rigid phalanges joined by soft flexures, modeled as rods with constant bending strain ($10$\,mm long, $16\times4$\,mm cross-section, $E=30$\,MPa, $\nu=0.45$, $\rho=1200$\,kg/m$^3$), and the tendons of the three fingers share one input, so a single pull closes all of them.
Each tendon runs straight between guides on the palm and the phalanges, and is modeled as a straight-line actuator (Appendix~\ref{app::actuation}).
The gantry has two prismatic joints and a revolute wrist, all coordinate-controlled (Section~\ref{sec::prescribed}), and a $6$\,cm box is a free rigid body moved only by contact.
The model has 18 DoF, and contact between the phalanges, the palm, the box, and the floor is resolved with NCP-ADMM ($\mu=0.8$, $h=1$\,ms), and the simulation runs $17.5$ times faster than real time on a single core.
The gantry follows a pick-and-place sequence while the tendon input closes and opens the fingers.
Figure~\ref{fig:app_snapshots}a shows the gripper orienting itself, grasping the box, carrying and turning it by $45^\circ$, lowering it, and releasing it.

\subsection{Quadruped Robot with Flexible Legs}
\label{sec::quadruped}

Quadrupeds have become agile and robust platforms for locomotion over rough terrain~\citep{Wensing2024Legged}.
Compliance, usually built into the joints, helps their legs absorb impacts and adapt to the ground~\citep{Sprowitz2013Cheetah}.
Here, the compliance lies in the links instead: we replace the rigid calves of a Unitree A1 quadruped with passive soft blades, which yields a hybrid soft-rigid robot (Figure~\ref{fig:app_fbd}b).
Inspired by running-blade prostheses~\citep{Ishigaki2025}, each blade is a $0.21$\,m rod precurved in the sagittal plane, with a $30\times8$\,mm rectangular cross-section, wide in the lateral direction, and a nylon-like material ($E=1.5$\,GPa, $\nu=0.39$, $\rho=1150$\,kg/m$^3$).
Only bending in the sagittal plane is active, with a cubic Legendre basis, so the model has 34 DoF: six for the floating trunk, twelve for the joints, and four for each blade.
Contact with the ground is resolved along the whole blade and on the rigid links, using ICF ($k=5\times10^5$\,N/m, $c=200$\,Ns/m, $\mu=0.8$) with rolling and spin resistance ($\mu_r=5$\,mm, $\mu_s=3$\,mm) and $h=2$\,ms; with 34 DoF, the simulation runs $8.7$ times faster than real time on a single core.
The coordinate-controlled leg joints follow a diagonal trot (period $1$\,s, duty factor $0.5$), and the trunk moves only through the contact forces on the blades.
Figure~\ref{fig:app_snapshots}b shows the resulting motion over 15\,s.

\subsection{Manipulation of a Deformable Linear Object}
\label{sec::dlo}

DLOs, such as cables and ropes, are handled in many domestic and industrial tasks~\citep{Sanchez2018Deformable}.
Here, a Baxter robot holds a DLO between its grippers and uses it to sweep objects off a table (Figure~\ref{fig:app_fbd}c).
The DLO, a soft rod ($1.2$\,m long, $10$\,mm radius, $E=1$\,MPa, $\nu=0.5$, $\rho=1000$\,kg/m$^3$), is clamped in the right gripper, and its tip is attached to the left gripper by a closed-chain joint.
The joints of the arms and the head are coordinate-controlled, so the task combines coordinate-controlled joints and a closed chain (Section~\ref{sec::constrained}).
Five rigid objects, including a sphere and a cylinder, rest freely on the table.
The DLO has torsion, bending, and stretch strains, each of order six, so the model has 73 DoF, and contact between the DLO, the table, the objects, and the floor is resolved with ICF ($k=10^5$\,N/m, $c=300$\,Ns/m, $\mu=0.5$, $h=2$\,ms), and the simulation runs $4.6$ times faster than real time on a single core.
Rolling and spin resistance, with $\mu_r=\mu_s=0.5$\,mm, are enabled at all contacts, as the sphere and the cylinder would otherwise roll without resistance.
The arms lower the DLO behind the objects and sweep it across the table, pushing the objects off its far edge (Figure~\ref{fig:app_snapshots}c).

\section{Experimental Study}
\label{sec::experiments}

\begin{figure}[t]
\centering
\includegraphics[width=\columnwidth]{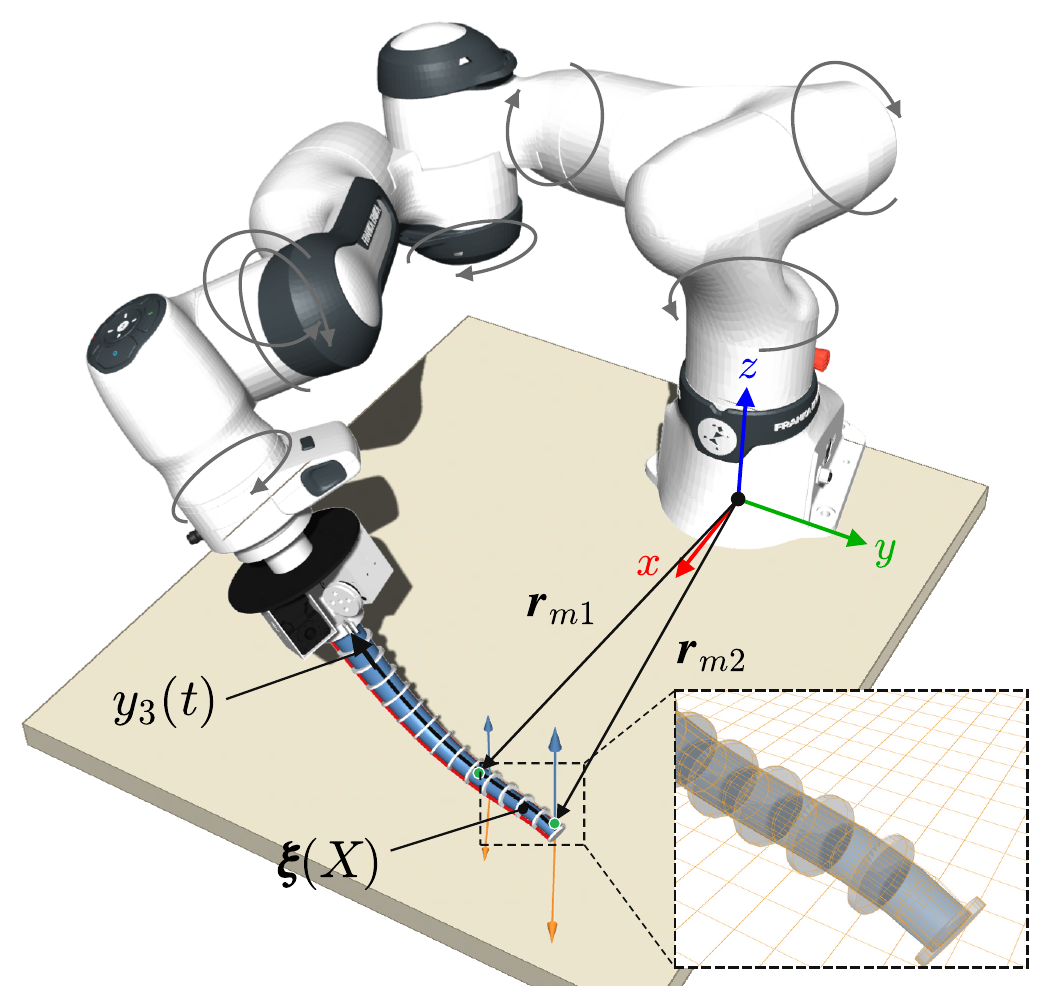}
\caption{Free-body diagram of the hybrid soft-rigid system. The seven joints of the arm (gray) follow the recorded angles, $\q_k=\bm{f}(t)$, and the tendons their displacements $y_a(t)$; taut tendons are red and slack ones black. $\bm{\xi}(X)$ is the strain of the rod, the blue and orange arrows are the normal and friction impulses, and $\bm{r}_{\mathrm{m1}}$ and $\bm{r}_{\mathrm{m2}}$ locate the markers in the frame of the arm. Inset: collision geometry showing truncated cone and disk proxies on the rod.}
\label{fig:exp_fbd}
\end{figure}

We compare the simulation with an experiment on a hybrid soft-rigid robot, a Franka FR3 arm with a TDCR whose actuation unit is mounted on the flange of the arm (Figure~\ref{fig:exp_fbd}).
In the experiment, the arm, following prescribed joint angles (Section~\ref{sec::prescribed}), lowers the TDCR onto a plane and drags it across in a zigzag while its three length-controlled tendons (Section~\ref{sec::cables}) are held at their reference length, $y_a=0$; finally, with the arm at rest, tendon 3 is pulled.

The actuation unit consists of three motor-driven pulleys, one per tendon.
The TDCR is a tapered silicone rod (Mold Star 30, Smooth-On) with 15 spacer disks, and three tendons, $120^\circ$ apart, run through holes in the disks and are anchored at the tip disk (Table~\ref{tab:experiment}).
The rod is modeled with Legendre strain bases (torsion and stretch of order 2, bending of order 4, shear inactive).
The tendons run straight between consecutive disks and are modeled as straight-line actuators (Appendix~\ref{app::actuation}) under the length control~\eqref{eq:cable}.
Each collision frame carries two proxies, the truncated cone of its rod interval and the disk itself, so that contact can occur on either.
These proxies are paired with the floor, the horizontal $xy$ plane on which the arm is mounted, and contact is resolved with rigid NCP-ADMM.
With the seven joints of the arm, the model has 23 DoF (Figure~\ref{fig:exp_fbd}), and its parameters are listed in Table~\ref{tab:experiment}.
The material parameters are taken from the datasheet of the silicone, with $E$ as its $100\%$ modulus, the damping is set to $\upsilon=1000$\,Pa$\cdot$s, and the friction coefficient is tuned against the measurements.

\begin{table}[t]
\centering
\small
\caption{Parameters of the TDCR model in the experiment. Dimensions are measured, material values are from the datasheet except the damping, which is set, and the friction coefficient is tuned.}
\label{tab:experiment}
\begin{tabular}{@{}ll@{}}
\toprule
Parameter & Value\\
\midrule
Rod length $L$ & $0.25$\,m\\
Rod radius, base to tip & $12.5$ to $5$\,mm\\
Spacer disks & 15\\
Disk spacing, first and others & $19.5$\,mm, $17.7$\,mm\\
Tendon radius, base to tip & $14$ to $6.5$\,mm\\
Actuation unit length & $103$\,mm\\
Density $\rho$, Poisson's ratio $\nu$ & $1120$\,kg/m$^3$, $0.5$\\
Young's modulus $E$ & $0.66$\,MPa\\
Damping $\upsilon$ & $1000$\,Pa$\cdot$s\\
Friction coefficient $\mu$ (disk--floor) & $0.175$\\
Time step $h$ & $1$\,ms\\
\bottomrule
\end{tabular}
\end{table}

Motion capture (OptiTrack, Prime 13 cameras, streamed with Motive 2.2 at $120$\,Hz) tracks two markers mounted radially on disks 11 and 15 of the TDCR, and three markers on the base of the arm, which give the frame of the arm, with origin on the floor at the base of the arm (Figure~\ref{fig:exp_fbd}).
The joint angles of the arm are recorded at $1$\,kHz and the motor angles of the pulleys at $9$\,Hz.
The simulation follows the recorded joint angles, so that tracking errors of the arm are not attributed to the model, and the tendon displacements $y_a$ follow the recorded motor angles.
The run starts with the TDCR hanging vertically and the tendons just taut, and the simulation starts from the static equilibrium of the TDCR under gravity in this pose.
This start pose is also used to place the model: a least-squares fit of the markers gives the offsets of the arm frame and of the continuum rod, and the remaining mismatch is absorbed into the marker positions, so that the error is zero at the start.
The friction coefficient, $\mu=0.175$, is tuned to minimize the error over the whole run.
The error is the RMS, over m1 and m2, of the distance between their measured and simulated positions, normalized by $L$.

\begin{figure*}[t]
\centering
\includegraphics[width=\textwidth]{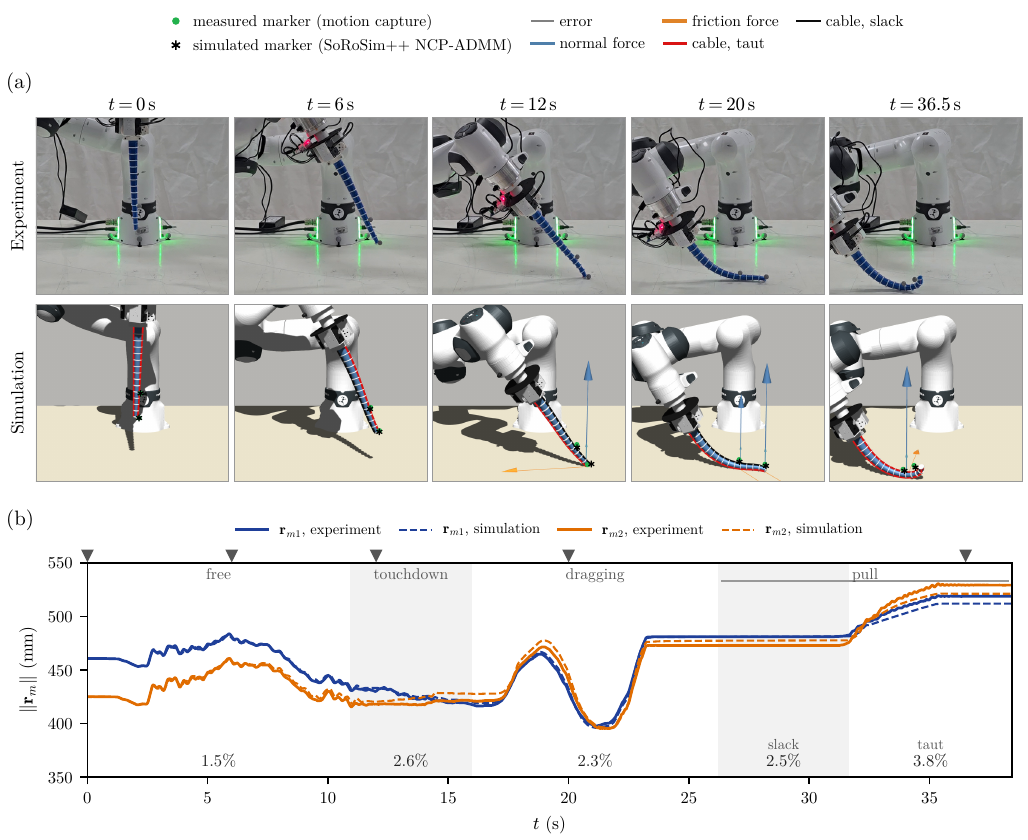}
\caption{Comparison with the experiment on the hybrid soft-rigid serial robot in contact with a plane. (a) Experiment and simulation from the same viewpoint, with the simulated normal (blue) and friction (orange) forces, taut (red) and slack (black) tendons, and measured (green) and simulated (black) markers. (b) Measured (solid) and simulated (dashed) distances $\|\bm{r}_{\mathrm{m1}}\|$ and $\|\bm{r}_{\mathrm{m2}}\|$, with the RMS marker error of each phase in \% of $L$; the triangles mark the snapshots in (a).}
\label{fig:experiment}
\end{figure*}

The run has three phases (Figure~\ref{fig:experiment}b).
In the free motion, the arm carries the hanging TDCR for about 11\,s until it touches the plane.
The arm then drags it for about 10\,s, the tip zigzagging over about $8$\,cm along the $x$-axis of the arm frame while advancing about $15$\,cm along its $y$-axis.
Finally, in the pull phase, tendon 3 is reeled in to $y_3=36$\,mm over $9.4$\,s and then held.
A tendon held at $y_a=0$ keeps its length, so it becomes taut and pulls when the deformation tends to lengthen its path, and goes slack when it shortens it.

Figure~\ref{fig:experiment}a compares the experiment and the simulation at five instants, with the simulated normal and friction forces on the TDCR, Figure~\ref{fig:experiment}b compares the measured and simulated distances $\|\bm{r}_{\mathrm{m1}}\|$ and $\|\bm{r}_{\mathrm{m2}}\|$ over the run, with the error of each phase, and the supplementary video shows the whole run side by side.
Over the whole run, the error is $2.5\%$ of $L$ ($6$\,mm); it is smallest in the free motion and peaks at $3.8\%$ as the tip reaches the plane.
In the dragging, as friction bends the TDCR, tendons 1 and 2 become taut while tendon 3 goes slack.
In the pull, tendon 3 first takes up about $13$\,mm of slack in the simulation before it becomes taut; at the end, the measured TDCR is curled further than the simulated one, by $7$ to $8$\,mm at the markers.
Likely sources of this discrepancy are the friction of the tendons in the disk holes, the clearance of the holes, and a nonuniform stiffness of the rod due to the embedded disks, none of which is modeled.
The simulation runs $9.3$ times faster than real time on a single core.

\section{Discussion and Conclusions}
\label{sec::Conclusion}

This work presents a contact mechanics framework for hybrid soft-rigid robots that resolves frictional contact, among soft bodies, rigid bodies, and their environment, in fast, large-deformation motion while retaining the few strain coordinates of the GVS model.
It integrates state-of-the-art components into a single pipeline: the GVS model, a Lagrangian convex decomposition of the rods, GJK-EPA collision detection with Coal, two contact solvers, and IMEX time stepping, each adapted to the stiff equations of motion of highly deformable and dynamic robots.
The two solvers follow the main paradigms of rigid-body simulation: a complementarity-based solver that solves the MCP of contact and constraints by ADMM, and a compliant solver that minimizes a convex cost by Newton's method.
Both include rolling and spin resistance and enforce closed chains, joint limits, length-controlled cables, and coordinate-controlled joints, so the framework covers robots of various topologies and morphologies, from serial arms and closed chains to floating-base legged robots.

The numerical tests show that a few DoF suffice for dynamic, contact-rich motion of hybrid soft-rigid robots.
For the cases studied, with 24 to 104 DoF against 177 to 908 for PyElastica, SoRoSim++ runs 2.4 to 12.3 times faster than real time on a single core, 17 to 250 times faster than PyElastica.
The applications show that the same pipeline scales to complete robots, in which soft and rigid bodies, closed chains, and coordinate-controlled joints interact through contact, in models of up to 73 DoF that run 4.6 to 17.5 times faster than real time.
In the experiment, although frictional contact is sensitive to surface variations and small pose deviations, the simulation follows the measured markers within 2.5\% of the robot length and predicts the tendons turning taut and slack as friction bends the robot.
The remaining discrepancy is attributed to unmodeled effects such as tendon friction in the disk holes.

Across the numerical tests, the two solvers agree within 0.4--4.0\% of the rod length, yet they are complementary.
NCP-ADMM enforces rigid non-penetration, the exact friction cone, and restitution.
Its problem, however, grows with the contact rows, and its first-order iterations slow down on redundant contacts, so contact resolution dominates its cost when many contacts are active, as in the rod drop (Section~\ref{sec::rod_drop}) and the frictional-moment test (Section~\ref{sec::rolling}).
ICF solves a problem of the size of the DoF in a few Newton iterations regardless of contact redundancy, which favors it for many nearly redundant contacts and for throughput-bound uses such as learning and real-time control; in exchange, its stiffness and damping must be tuned, and its lagged friction may be inaccurate near stick--slip transitions.

Several limitations remain.
The proxies of LCD do not deform with the rod, so the collision surface opens or overlaps under large deformation; refining the collision points reduces this error.
As in most physics engines, contact is explicit in $\q$, which introduces an $\mathcal{O}(h)$ geometric error, neglects the contact stiffness $\partial(\J_c^T\bm{\lambda}_c)/\partial\q$, and requires small time steps for fast motions; fully implicit schemes avoid this at a higher cost per step.
Future work includes proxies that follow the local strain of the rod, an implicit treatment of the contact geometry, which could improve accuracy and allow larger time steps, possibly reducing the overall cost despite a higher cost per step, and friction between cables and their guides.

The framework is implemented in SoRoSim++ \citep{SoRoSimpp}, an open-source C++ physics engine that extends the SoRoSim MATLAB toolbox \citep{Mathew2022}.
The engine is modular: new collision geometries, contact laws, and solvers plug into the same collision pipeline and contact stage, and can be compared directly with the existing ones on the same scenes.
We hope it serves as a common basis for developing and comparing contact algorithms for soft and hybrid soft-rigid robots, toward simulation tools as mature as those available for rigid robots.

\appendix
\addcontentsline{toc}{section}{Appendices}
\section*{Appendices}
\setcounter{equation}{0}
\renewcommand{\theequation}{A\arabic{equation}}

\section{\texorpdfstring{$SE(3)$}{SE(3)} Operators and GVS Formulas}
\label{app::GVS}

\subsection{\texorpdfstring{$SE(3)$}{SE(3)} Operators and Joint Motion Subspace}

For a screw vector $\bm{\mathcal{V}}=[\bm{w}^T\;\bm{v}^T]^T\in\mathbb{R}^6$ and $\bm{g}\in SE(3)$ with rotation $\bm{R}$ and position $\bm{r}$,
\begin{equation}
\begin{gathered}
\widehat{\bm{\mathcal{V}}}=\begin{bmatrix}\widetilde{\bm{w}}&\bm{v}\\\bm{0}&0\end{bmatrix},\qquad
\mathrm{ad}_{\bm{\mathcal{V}}}=\begin{bmatrix}\widetilde{\bm{w}}&\bm{0}\\\widetilde{\bm{v}}&\widetilde{\bm{w}}\end{bmatrix},\qquad
\mathrm{ad}^*_{\bm{\mathcal{V}}}=-\mathrm{ad}_{\bm{\mathcal{V}}}^T,\\
\mathrm{Ad}_{\bm{g}}=\begin{bmatrix}\bm{R}&\bm{0}\\\widetilde{\bm{r}}\bm{R}&\bm{R}\end{bmatrix},\qquad
\mathrm{Ad}^*_{\bm{g}}=\mathrm{Ad}_{\bm{g}}^{-T}=\begin{bmatrix}\bm{R}&\widetilde{\bm{r}}\bm{R}\\\bm{0}&\bm{R}\end{bmatrix},
\end{gathered}
\end{equation}
where $\mathrm{ad}$ and $\mathrm{ad}^*$ are the adjoint and coadjoint operators of $se(3)$, $\mathrm{Ad}$ and $\mathrm{Ad}^*$ the adjoint and coadjoint maps of $SE(3)$, and $\widetilde{(\cdot)}$ is the skew-symmetric matrix of a vector in $\mathbb{R}^3$.
With $\theta=\|\bm{w}\|$, the exponential map and the tangent operator are
\begin{equation}
\begin{aligned}
\exp(\widehat{\bm{\mathcal{V}}})&=\bm{I}_4+\widehat{\bm{\mathcal{V}}}+\frac{1-\cos\theta}{\theta^2}\widehat{\bm{\mathcal{V}}}^2+\frac{\theta-\sin\theta}{\theta^3}\widehat{\bm{\mathcal{V}}}^3,\\
\bm{T}_{\bm{\mathcal{V}}}&=\bm{I}_6+\sum_{r=1}^{4}f_r(\theta)\,\mathrm{ad}_{\bm{\mathcal{V}}}^r,
\end{aligned}
\end{equation}
with
\begin{equation}
\begin{aligned}
f_1&=\frac{4-4\cos\theta-\theta\sin\theta}{2\theta^2}, & f_2&=\frac{4\theta-5\sin\theta+\theta\cos\theta}{2\theta^3},\\
f_3&=\frac{2-2\cos\theta-\theta\sin\theta}{2\theta^4}, & f_4&=\frac{2\theta-3\sin\theta+\theta\cos\theta}{2\theta^5}.
\end{aligned}
\end{equation}
With the tangent operator, the joint motion subspace of a virtual joint is $\bm{S}_\alpha=\bm{T}_{\bm{\Omega}_\alpha}\bm{Z}_\alpha$, where $\bm{Z}_\alpha$, the derivative of $\bm{\Omega}_\alpha$~\eqref{eq:magnus} with respect to $\q$, is
\begin{equation}
\begin{aligned}
\bm{Z}_\alpha=\;&\frac{\Delta X_\alpha}{2}\big(\bm{\Phi}_{\xi,1}+\bm{\Phi}_{\xi,2}\big)\\
&+\frac{\sqrt{3}\Delta X_\alpha^2}{12}\big(\mathrm{ad}_{\bm{\xi}_1}\bm{\Phi}_{\xi,2}-\mathrm{ad}_{\bm{\xi}_2}\bm{\Phi}_{\xi,1}\big),
\end{aligned}
\end{equation}
which reduces to $\bm{Z}_\alpha=\bm{\Phi}_\xi$ for a rigid joint.
Finally, the inverse of the exponential map, used for the closure residual~\eqref{eq:cl_constraint}, is the logarithm map $\log(\bm{g})=\widehat{\bm{\mathcal{V}}}$; with $\theta=\arccos\big((\mathrm{tr}\,\bm{R}-1)/2\big)$,
\begin{equation}
\begin{aligned}
\log(\bm{g})=\;&\frac{1}{2(1-\cos\theta)\sin\theta}\big(c_0\bm{I}_4-c_1\bm{g}+c_2\bm{g}^2-c_3\bm{g}^3\big),\\
c_0&=\theta\cos2\theta-\sin\theta,\\
c_1&=\theta\cos\theta+2\theta\cos2\theta-\sin\theta-\sin2\theta,\\
c_2&=2\theta\cos\theta+\theta\cos2\theta-\sin\theta-\sin2\theta,\\
c_3&=\theta\cos\theta-\sin\theta.
\end{aligned}
\label{eq:logSE3}
\end{equation}

\subsection{Straight-Line Actuators}
\label{app::actuation}

A cable threaded through guide holes, such as one passing through the spacer disks of a TDCR or along the phalanges of a finger, runs straight between consecutive guides instead of following~\eqref{eq:actuation}.
Cable $a$ then passes through $m_a$ via points, each fixed at the offset $\bm{d}_{a,s}$ in a frame with pose $(\bm{R}_s,\bm{r}_s)$ and Jacobian $\J_s$: the frame of a rigid body, or the frame at $X_s$ of a rod given by~\eqref{eq:collision_frame}.
With the via points $\bm{r}_{a,s}=\bm{r}_s+\bm{R}_s\bm{d}_{a,s}$ and the unit vectors $\hat{\bm{t}}_{a,s}$ from $\bm{r}_{a,s}$ to $\bm{r}_{a,s+1}$, the cable length and its Jacobian are
\begin{equation}
\begin{gathered}
l_a(\q)=\sum_{s=1}^{m_a-1}\big\|\bm{r}_{a,s+1}-\bm{r}_{a,s}\big\|,\\
\bm{B}_a=\Big(\frac{\partial l_a}{\partial\q}\Big)^T=\sum_{s=1}^{m_a}\J_s^T\begin{bmatrix}\widetilde{\bm{d}}_{a,s}\bm{f}_{a,s}\\\bm{f}_{a,s}\end{bmatrix},\\
\bm{f}_{a,s}=\bm{R}_s^T\big(\hat{\bm{t}}_{a,s-1}-\hat{\bm{t}}_{a,s}\big),
\end{gathered}
\label{eq:straight_actuation}
\end{equation}
with $\hat{\bm{t}}_{a,0}=\hat{\bm{t}}_{a,m_a}=\bm{0}$.
The column $\bm{B}_a$ replaces~\eqref{eq:actuation} in the actuation force $\bm{B}\bm{u}$: a tension $-u_a$ pulls each via point towards its neighbors along the cable, with the wrench $-u_a[(\widetilde{\bm{d}}_{a,s}\bm{f}_{a,s})^T\;\bm{f}_{a,s}^T]^T$ in its frame.
For a length-controlled cable, $l_a$ and $\bm{B}_a$ enter~\eqref{eq:cable} unchanged.
Friction at the guides is neglected.

\section{NCP-ADMM Details}
\label{app::NCP}

\subsection{Constrained Problem}
\label{app::NCP_problem}

Substituting~\eqref{eq:momentum_all} into the laws of Section~\ref{sec::constrained} gives the MCP
\begin{equation}
\begin{gathered}
\bm{\sigma}=\bm{G}\bm{\lambda}+\bm{\sigma}^{\mathrm{f}},\qquad
\mathcal{K}\ni\bm{\lambda}\perp\bm{\sigma}+\bm{\Gamma}(\bm{\sigma})\in\mathcal{K}^*,\\
\mathcal{K}=\mathbb{R}^{m}\times\mathbb{R}_{\geq0}^{m_{\mathrm{jl}}+m_{\mathrm{len}}}\times\mathcal{K}_c,\\
\mathcal{K}^*=\{\bm{0}\}\times\mathbb{R}_{\geq0}^{m_{\mathrm{jl}}+m_{\mathrm{len}}}\times\mathcal{K}_c^*,
\end{gathered}
\label{eq:MCP}
\end{equation}
with the Delassus matrix $\bm{G}=\J_\lambda\A^{-1}\J_\lambda^T$ and the free constraint velocity $\bm{\sigma}^{\mathrm{f}}=\J_\lambda\qdf-\bm{b}$.
Here $m$, $m_{\mathrm{jl}}$, and $m_{\mathrm{len}}$ are the numbers of closure, joint-limit, and cable rows, and $\bm{\Gamma}$ applies $\bm{\Gamma}_c$ to the contacts and vanishes in the other rows.
Without these constraints,~\eqref{eq:MCP} reduces to the NCP~\eqref{eq:NCP_ext}.
With coordinate-controlled joints, $\bm{G}=\J_{\lambda,u}\A_{uu}^{-1}\J_{\lambda,u}^T$ and $\bm{\sigma}^{\mathrm{f}}=\J_{\lambda,u}\qdf_u+\J_{\lambda,k}\qd_{k,n+1}-\bm{b}$, as in~\eqref{eq:momentum_u}.

The contact offset $\bm{b}_c$ has zero angular entries and, in the normal direction,
\begin{equation}
b_N=\begin{cases}
\max\!\big(-\bar{\beta}_{\phi}\phi/h,\;e\,(-v_{N,n})^+\big), & \phi\leq h\,(-v_{N,n})^+,\\
-\phi/h, & \text{otherwise},
\end{cases}
\end{equation}
where $\bar{\beta}_{\phi}=\beta_{\phi}$ for penetration ($\phi<0$) and $\bar{\beta}_{\phi}=1$ otherwise, so that a gap closes within the step and only the penetration is corrected gradually, by the Baumgarte factor $\beta_{\phi}\in(0,1]$.
Restitution follows the Moreau--Jean impact law \citep{Moreau1988}, with the coefficient $e\in[0,1]$ applied to the approach velocity at the start of the step, $v_{N,n}$, at every point that reaches the surface within the step; a resting contact has $v_{N,n}\approx0$ and thus no restitution target.

\subsection{ADMM Solver}
\label{app::NCP_solver}

ADMM splits the impulses into a free copy $\bm{\lambda}$ and a copy $\bm{y}$ constrained to $\mathcal{K}$, coupled by the dual variable $\bm{z}$.
With the proximal weight $\varepsilon_{\mathrm{prox}}=10^{-6}$ and the damped penalty $\bar{\rho}_{\mathrm{ADMM}}=\rho_{\mathrm{ADMM}}/2$, each iteration performs, in order, the updates
\begin{align}
\bm{y}&\leftarrow\mathrm{P}_{\mathcal{K}}\big(\bm{\lambda}-\bm{z}/\bar{\rho}_{\mathrm{ADMM}}\big),\\
\bm{\lambda}&\leftarrow\big(\bm{G}+(\varepsilon_{\mathrm{prox}}+\bar{\rho}_{\mathrm{ADMM}})\bm{I}\big)^{-1}\nonumber\\
&\qquad\big(-\bm{\sigma}^{\mathrm{f}}-\bm{\Gamma}(\bm{z})+\varepsilon_{\mathrm{prox}}\bm{\lambda}+\bar{\rho}_{\mathrm{ADMM}}\,\bm{y}+\bm{z}\big),\\
\bm{z}&\leftarrow\bm{z}-\bar{\rho}_{\mathrm{ADMM}}\big(\bm{\lambda}-\bm{y}\big),
\end{align}
that is, a projection, a linear solve whose matrix changes only with $\rho_{\mathrm{ADMM}}$, and a dual update.
The De Saxc\'e term is frozen at the previous dual iterate, which keeps the $\bm{\lambda}$-update linear; since $\bm{\Gamma}_c$ depends only on the tangential components, which $\bm{z}=\bm{\sigma}+\bm{\Gamma}(\bm{\sigma})$ shares with $\bm{\sigma}$, this equals evaluating it at the previous contact velocity.
The iterations are accelerated by Anderson acceleration \citep{WalkerNi2011,Zhang2019ADMM}, in all the tests of Section~\ref{sec::verification}: the next $(\bm{\lambda},\bm{z})$ is extrapolated from the last eight iterates by a least-squares fit of the differences of $\bm{z}$, and the plain iterate is used, with the history cleared, whenever the extrapolation increases the primal residual.
Once the contact modes of the iterate, open, sticking, or sliding for each contact, separately for its force, rolling, and spin parts, and active or inactive for each one-sided row, stay unchanged over three iterations, the iterate is polished, as in OSQP \citep{Stellato2020}: the NCP restricted to these modes, a square system of equations that is linear except for the slip directions of the sliding contacts, is solved by Newton's method from the ADMM iterate, and a mode is switched, one at a time, when the result violates it.
The polished impulses are accepted only if they pass the stopping tests below, and the iterations continue otherwise; the attempts are budgeted so that over a run they cost at most about as much as the ADMM iterations.
Polishing removes the slow tail of ADMM on redundant contacts, whose Delassus matrix is ill-conditioned.

The projection $\mathrm{P}_{\mathcal{K}}$ acts block by block: it leaves the closure impulses unchanged, clips the joint-limit and cable impulses at zero, and projects each contact onto its cone.
For a contact with $\bm{x}=[\bm{x}_T^T\;x_N]^T$, the projection onto the friction cone $\mathcal{K}_\mu$ is
\begin{equation}
\mathrm{P}_{\mathcal{K}_\mu}(\bm{x})=
\begin{cases}
\bm{x}, & \|\bm{x}_T\|\leq\mu x_N,\\
\bm{0}, & \mu\|\bm{x}_T\|\leq-x_N,\\
s\,\begin{bmatrix}\mu\,\hat{\bm{x}}_T\\ 1\end{bmatrix}, & \text{otherwise},
\end{cases}
\end{equation}
with $\hat{\bm{x}}_T=\bm{x}_T/\|\bm{x}_T\|$ and $s=(\mu\|\bm{x}_T\|+x_N)/(\mu^2+1)$.
With rolling and spin, the block $[\bm{x}_r^T\;x_s\;\bm{x}_T^T\;x_N]^T$ is projected onto the extended cone $\|\bm{x}_T\|\leq\mu x_N$, $\|\bm{x}_r\|\leq\mu_r x_N$, $|x_s|\leq\mu_s x_N$.
For a given normal component $y_N\geq0$, the projection clips $\bm{x}_T$, $\bm{x}_r$, and $x_s$ to their bounds, and $y_N$ minimizes the convex piecewise quadratic
\begin{equation}
(y_N-x_N)^2+\sum_{i}\big(\max(d_i-\mu_iy_N,0)\big)^2,
\end{equation}
with $(\mu_i,d_i)\in\{(\mu,\|\bm{x}_T\|),(\mu_r,\|\bm{x}_r\|),(\mu_s,|x_s|)\}$, whose minimizer is found in closed form by checking at most three breakpoints $d_i/\mu_i$.
Moments act through rotational inertia and local compliance, so the diagonal entries of $\bm{G}$ for the angular rows can differ from those of the normal row by orders of magnitude, which slows the iterations under the single penalty $\rho_{\mathrm{ADMM}}$. The angular rows of each contact are therefore scaled so that their diagonal entries equal that of its normal row, and $\mu_r$ and $\mu_s$ are divided by the same factors, which leaves the cone, and thus the solution, unchanged.

Starting from the impulses and, by default, the penalty of the previous step (warm start), the iterations stop when the primal residual $\|\bm{\lambda}-\bm{y}\|_\infty$, the dual residual $\bar{\rho}_{\mathrm{ADMM}}\|\Delta\bm{\lambda}\|_\infty$, with $\Delta\bm{\lambda}$ the change of $\bm{\lambda}$ over the iteration, and the complementarity $\max_j|\bm{y}_j^T\bm{z}_j|$ fall below a prescribed tolerance, between $10^{-8}$ and $10^{-5}$ in our tests.

\section{Irrotational Contact Fields}
\label{app::ICF}

\subsection{Constrained Problem}
\label{app::ICF_problem}

With the constraints of Section~\ref{sec::constrained}, ICF solves
\begin{equation}
\begin{aligned}
\min_{\qd}\;&\frac{1}{2}\|\qd-\qdf\|_{\A}^2+\sum_{j}\ell_j(\J_{c,j}\qd)+\frac{1}{2}\|\bm{\sigma}_{\mathrm{cl}}\|_{\bm{R}_{\mathrm{cl}}^{-1}}^2\\
&+\frac{1}{2}\|\min(\bm{0},\bm{\sigma}_{\mathrm{jl}})\|_{\bm{R}_{\mathrm{jl}}^{-1}}^2+\frac{1}{2}\|\min(\bm{0},\bm{\sigma}_{\mathrm{len}})\|_{\bm{R}_{\mathrm{len}}^{-1}}^2,
\end{aligned}
\label{eq:ICF_full}
\end{equation}
with $\bm{\sigma}=\J_\lambda\qd-\bm{b}$ as in~\eqref{eq:momentum_all}, so that the impulses are $\bm{\lambda}_{\mathrm{cl}}=-\bm{R}_{\mathrm{cl}}^{-1}\bm{\sigma}_{\mathrm{cl}}$, $\bm{\lambda}_{\mathrm{jl}}=-\bm{R}_{\mathrm{jl}}^{-1}\min(\bm{0},\bm{\sigma}_{\mathrm{jl}})$, and $\bm{\lambda}_{\mathrm{len}}=-\bm{R}_{\mathrm{len}}^{-1}\min(\bm{0},\bm{\sigma}_{\mathrm{len}})$.
It reduces to~\eqref{eq:ICF_opt} without these constraints.
The one-sided terms act only on the active rows, a taut cable or a joint at its bound, and vanish otherwise.
All three compliances follow the near-rigid regularization of \citet{Castro2023SAP}: a row $\bm{j}$ of $\J_\lambda$ takes the diagonal entry
\begin{equation}
R=\frac{\beta_{\mathrm{ICF}}^2}{4\pi^2}\,\bm{j}\A^{-1}\bm{j}^T,
\end{equation}
so that it behaves as a stiff spring of period $\beta_{\mathrm{ICF}} h$.
The closure rows take $\beta_{\mathrm{ICF}}=1$, the shortest period that the step resolves, and the one-sided cable and joint-limit rows the stiffer $\beta_{\mathrm{ICF}}=0.1$, which limits their violation when active.
With coordinate-controlled joints, the compliances are computed with $\A_{uu}$ and the reduced rows of $\J_{\lambda,u}$~\eqref{eq:momentum_u}.

\subsection{Newton Solver}
\label{app::ICF_solver}

The gradient and the Hessian of the cost $\ell(\qd)$ of~\eqref{eq:ICF_full} are
\begin{equation}
\begin{aligned}
\nabla\ell&=\A(\qd-\qdf)-\J_\lambda^T\bm{\lambda},\\
\bm{H}&=\A+\sum_{j}\J_{c,j}^T\bm{W}_{c,j}\J_{c,j}+\J_{\mathrm{cl}}^T\bm{R}_{\mathrm{cl}}^{-1}\J_{\mathrm{cl}}\\
&\quad+\bm{B}_{\mathrm{len}}\bm{E}_{\mathrm{len}}\bm{R}_{\mathrm{len}}^{-1}\bm{B}_{\mathrm{len}}^T+\J_{\mathrm{jl}}^T\bm{E}_{\mathrm{jl}}\bm{R}_{\mathrm{jl}}^{-1}\J_{\mathrm{jl}},
\end{aligned}
\end{equation}
which extends~\eqref{eq:hessian}, where the diagonal matrices $\bm{E}_{\mathrm{len}}$ and $\bm{E}_{\mathrm{jl}}$ select the active rows.
The contact blocks $\bm{W}_{c,j}=\mathrm{diag}(\bm{W}_{\omega,j},\bm{W}_{v,j})$, with $\bm{W}_{v,j}=\bm{W}_{vN}+\bm{W}_{vT}$, are positive semidefinite.
For $f_N>0$, differentiating~\eqref{eq:rw_compliant} at $\delta=-\phi-hv_N$ gives
\begin{equation}
-\frac{\partial\lambda_{vN}}{\partial v_N}=
\begin{cases}
hk\left[h(1-dv_N)+\delta d\right], & \text{HC},\\
h\left(hk+c\right), & \text{KV},
\end{cases}
\end{equation}
which is nonnegative, so that $\bm{W}_{vN}=(-\partial\lambda_{vN}/\partial v_N)\,\n\n^T\succeq0$.
With $\bm{P}_T=\bm{I}-\n\n^T$ and $\hat{\bm{t}}_s=\bm{v}_T/\sqrt{\|\bm{v}_T\|^2+\varepsilon_s^2}$, friction gives
\begin{equation}
\bm{W}_{vT}=-\frac{\partial\bm{\lambda}_{vT}}{\partial\vc}=\frac{\mu\,\bar{\lambda}_{vN}}{\sqrt{\|\bm{v}_T\|^2+\varepsilon_s^2}}\big(\bm{I}-\hat{\bm{t}}_s\hat{\bm{t}}_s^T\big)\bm{P}_T\succeq0,
\end{equation}
since $\hat{\bm{t}}_s$ is tangential with $\|\hat{\bm{t}}_s\|<1$, making $(\bm{I}-\hat{\bm{t}}_s\hat{\bm{t}}_s^T)\bm{P}_T$ symmetric positive semidefinite.
Likewise, with $\hat{\bm{r}}_s=\bm{\omega}_T/\sqrt{\|\bm{\omega}_T\|^2+\varepsilon_\omega^2}$ and $\omega_s=\sqrt{\omega_N^2+\varepsilon_\omega^2}$, rolling and spin give
\begin{equation}
\begin{aligned}
\bm{W}_\omega=-\frac{\partial\bm{\lambda}_\omega}{\partial\bm{\omega}_c}&=\frac{\mu_r\,\bar{\lambda}_{vN}}{\sqrt{\|\bm{\omega}_T\|^2+\varepsilon_\omega^2}}\big(\bm{I}-\hat{\bm{r}}_s\hat{\bm{r}}_s^T\big)\bm{P}_T\\
&\quad+\mu_s\,\bar{\lambda}_{vN}\,\frac{\varepsilon_\omega^2}{\omega_s^3}\,\n\n^T\succeq0 .
\end{aligned}
\end{equation}
A symmetric positive semidefinite Jacobian implies an irrotational field derived from a convex potential, so the cost is convex and, with $\A\succ0$, $\bm{H}$ is SPD.

With $\bm{S}_{\mathrm{N}}=\mathrm{diag}(\sqrt{H_{ii}})$, the Newton step solves $(\bm{S}_{\mathrm{N}}^{-1}\bm{H}\bm{S}_{\mathrm{N}}^{-1})(\bm{S}_{\mathrm{N}}\Delta\qd)=-\bm{S}_{\mathrm{N}}^{-1}\nabla\ell$, whose matrix has a unit diagonal.
Since the constraint terms of $\bm{H}$ have low rank when few rows are loaded, the step is instead computed from the factorization of $\A$, already available from the contact-free step, by the Woodbury identity whenever an operation count shows it to be cheaper; both give the same step.
The step length is the root of the directional derivative of the convex cost, found by Newton's method safeguarded by bisection, which accounts for the rows that become active or inactive along the step.

\section{Simulation Details}
\label{app::simdetails}

\subsection{Choice of Discretization}
\label{app::convergence}

\begin{figure}[t]
\centering
\includegraphics[width=\columnwidth]{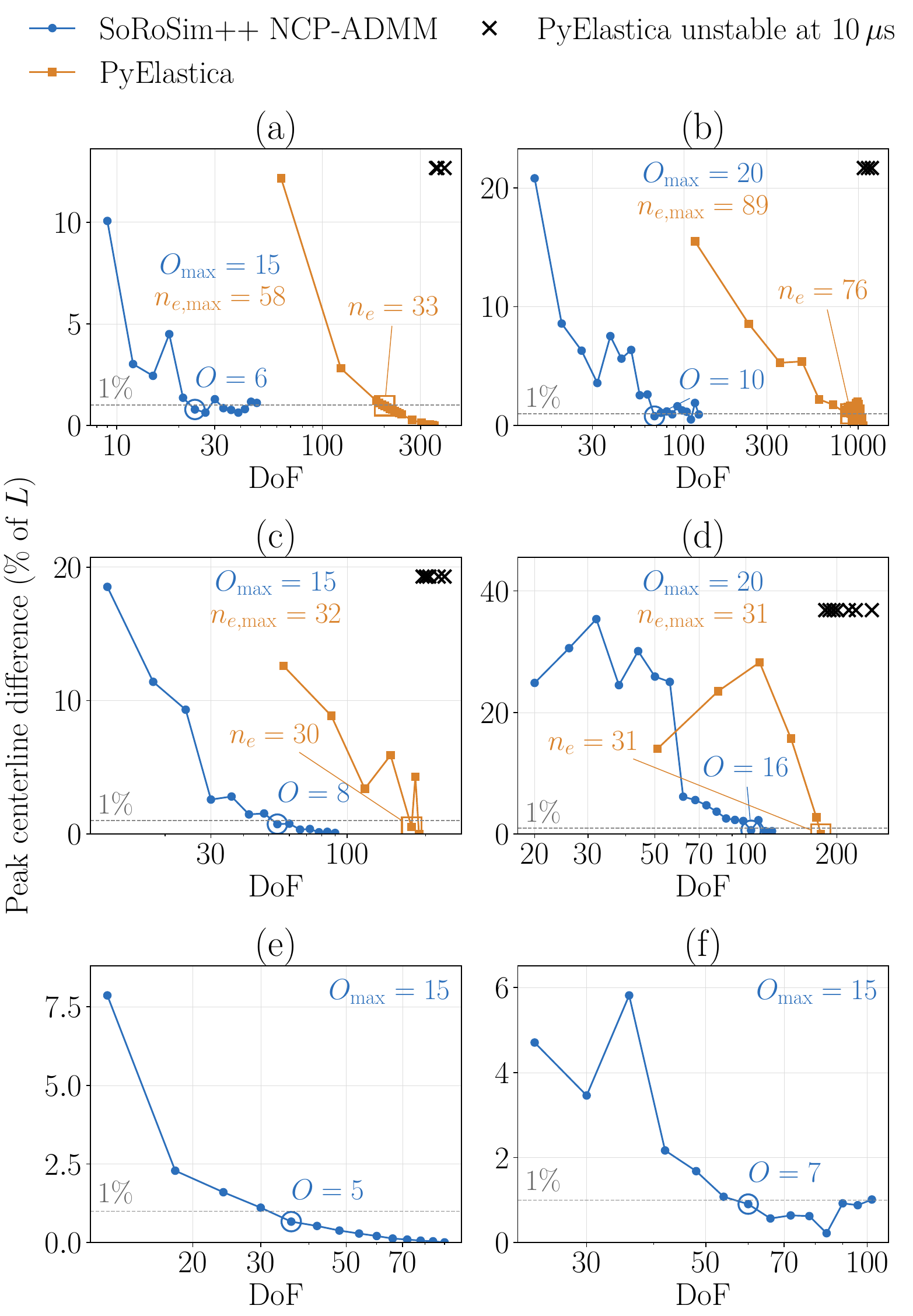}
\caption{Peak centerline difference of SoRoSim++ (NCP-ADMM, Legendre order $O$) and PyElastica (number of elements $n_e$) with respect to their finest discretization versus DoF (log scale), for (a) the rod drop (Section~\ref{sec::rod_drop}), (b) pendulums (Section~\ref{sec::pendulums}), (c) cantilever with friction (Section~\ref{sec::cantilever}), (d) self-contact (Section~\ref{sec::self_contact}), (e) TDCR (Section~\ref{sec::tdcr}), and (f) frictional moments (Section~\ref{sec::rolling}). The chosen discretizations are circled, and crosses mark PyElastica meshes that are unstable at $h=10~\mu$s.}
\label{fig:convergence}
\end{figure}

For the six tests in Figure~\ref{fig:convergence}, the discretization is chosen by refining it at a fixed time step, $h=1$~ms for SoRoSim++ and $h=10~\mu$s for PyElastica, and comparing each run with a reference computed with the finest discretization.
For PyElastica, the finest discretization is the largest mesh that remains stable at $h=10~\mu$s, since the stable step of its explicit integration shrinks with the square of the element length.
The error of a run is the RMS over the centerline, sampled at equally spaced material points, of its position difference from the reference, maximized over time and normalized by the rod length $L$.
Each simulator then uses its coarsest discretization with an error below 1\%, listed in Table~\ref{tab:comparison}.
PyElastica does not converge within 1\% before it becomes unstable in the cantilever, where 30 elements are within 1\% of 32 but 31 differ by 4.3\%, and in the self-contact test, where 31 elements is the finest stable mesh and 30 differ by 2.8\%.
In the self-contact test, the peak error is dominated by the timing of the snap into self-contact and therefore scatters between neighboring discretizations (Figure~\ref{fig:convergence}d).

\subsection{Mismatch over Time}
\label{app::mismatch}

\begin{figure}[t]
\centering
\includegraphics[width=\columnwidth]{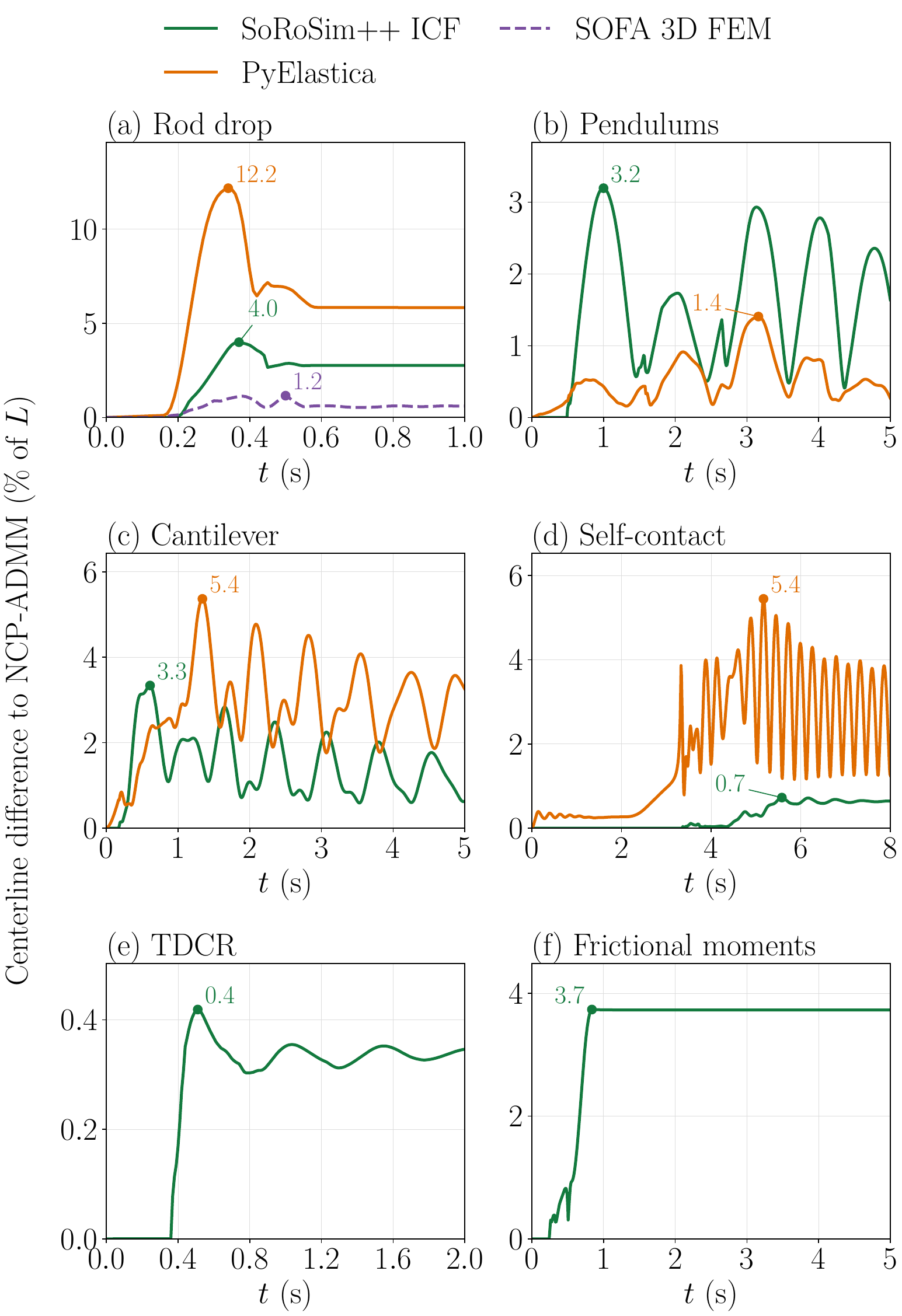}
\caption{RMS centerline difference from NCP-ADMM over time, whose peak (marked) is the mismatch in Table~\ref{tab:comparison}, for (a) the rod drop, (b) pendulums, (c) cantilever with friction, (d) self-contact, (e) TDCR, and (f) frictional moments with rolling and spin resistance.}
\label{fig:mismatch_time}
\end{figure}

Figure~\ref{fig:mismatch_time} shows how the mismatch of Table~\ref{tab:comparison} evolves over time.
The difference between ICF and NCP-ADMM peaks at an impact or a snap into contact and stays at or below that level afterwards: it settles near 3\% of $L$ in the rod drop, decays below 2\% in the cantilever, and stays below 1\% in the self-contact and TDCR tests.
In the frictional-moment test, it stays at its peak of 3.7\% once the rod comes to rest, as the two solvers stop it at slightly different positions.
SOFA stays within 1.2\% of NCP-ADMM throughout the rod drop.
PyElastica stays within 1.4\% of NCP-ADMM in the pendulums, closer than ICF, but its difference remains large after impact in the rod drop, ending near 6\%, and oscillates up to 5.4\% in the cantilever.
In the self-contact test, it differs by less than 1\% before contact, rises at the snap, and oscillates between 1 and 5.4\% as the plectoneme wraps.

\subsection{Computational Cost}
\label{app::timing}

\begin{table*}[t]
\small\sf\centering
\caption{Model size and cost per step of SoRoSim++: rigid and virtual joints, collision proxies, and proxy pairs checked for collision; time per step $t_{\mathrm{step}}$ (in $\mu$s), split into the contact-free step $t_{\mathrm{f}}$, collision kinematics $t_{\mathrm{col}}$, and contact resolution $t_{\mathrm{res}}$; average number of active contacts $n_{\mathrm{c}}$; and solver iterations per step with an active inequality constraint (a contact or, in the TDCR, the tendon), mean (max).}
\label{tab:cost}
\setlength{\tabcolsep}{5pt}
\begin{tabular}{lrrrrlrrrrrr}
\toprule
Test & DoF & Joints & Proxies & Pairs & Solver & $t_{\mathrm{step}}$ & $t_{\mathrm{f}}$ & $t_{\mathrm{col}}$ & $t_{\mathrm{res}}$ & $n_{\mathrm{c}}$ & Iterations \\
\midrule
\multirow{2}{*}{\ref{sec::rod_drop} Rod drop} & \multirow{2}{*}{24} & \multirow{2}{*}{13} & \multirow{2}{*}{33} & \multirow{2}{*}{32} & NCP-ADMM & 187 & 18 & 44 & 124 & 17.6 & 24.2 (485) \\
 & & & & & ICF & 79 & 18 & 45 & 16 & 18.3 & 1.6 (11) \\
\multirow{2}{*}{\ref{sec::pendulums} Pendulums} & \multirow{2}{*}{68} & \multirow{2}{*}{30} & \multirow{2}{*}{96} & \multirow{2}{*}{2304} & NCP-ADMM & 122 & 88 & 33 & 1 & 0.1 & 2.3 (14) \\
 & & & & & ICF & 127 & 86 & 39 & 2 & 1.0 & 1.6 (6) \\
\multirow{2}{*}{\ref{sec::cantilever} Cantilever} & \multirow{2}{*}{54} & \multirow{2}{*}{12} & \multirow{2}{*}{65} & \multirow{2}{*}{64} & NCP-ADMM & 98 & 49 & 41 & 8 & 2.5 & 4.4 (97) \\
 & & & & & ICF & 107 & 52 & 44 & 11 & 2.7 & 2.7 (11) \\
\multirow{2}{*}{\ref{sec::self_contact} Self-contact} & \multirow{2}{*}{104} & \multirow{2}{*}{22} & \multirow{2}{*}{36} & \multirow{2}{*}{595} & NCP-ADMM & 398 & 195 & 119 & 83 & 12.5 & 9.4 (86) \\
 & & & & & ICF & 367 & 199 & 119 & 48 & 11.9 & 1.0 (3) \\
\multirow{2}{*}{\ref{sec::tdcr} TDCR} & \multirow{2}{*}{36} & \multirow{2}{*}{9} & \multirow{2}{*}{129} & \multirow{2}{*}{128} & NCP-ADMM & 130 & 26 & 85 & 19 & 4.3 & 7.3 (91) \\
 & & & & & ICF & 126 & 26 & 85 & 14 & 5.2 & 2.8 (9) \\
\multirow{2}{*}{\ref{sec::rolling} Frictional moments} & \multirow{2}{*}{60} & \multirow{2}{*}{12} & \multirow{2}{*}{18} & \multirow{2}{*}{33} & NCP-ADMM & 265 & 50 & 57 & 156 & 16.5 & 15.4 (339) \\
 & & & & & ICF & 169 & 49 & 58 & 61 & 16.5 & 1.3 (10) \\
\bottomrule
\end{tabular}
\end{table*}

Table~\ref{tab:cost} lists the model size of each SoRoSim++ test of Section~\ref{sec::verification} and splits its time per step into the main stages.
The collision kinematics remain cheap even with many collision pairs.
The contact resolution $t_{\mathrm{res}}$ dominates the cost of NCP-ADMM only when many contacts are active at once, as in the rod drop, where the rod lies on the ground, and in the frictional-moment test; elsewhere, $t_{\mathrm{f}}$ and $t_{\mathrm{col}}$ dominate, and the two solvers cost about the same.
ICF converges quadratically, in 1.0--2.8 Newton iterations per step with contact on average, whereas NCP-ADMM converges linearly, in 2.3--24.2 iterations, each of which is cheap.
In the frictional-moment test, rolling and spin resistance raise $t_{\mathrm{res}}$ of NCP-ADMM from 63 to 156~$\mu$s, mostly because each contact block grows from three to six rows, whereas that of ICF, whose problem keeps the size of the DoF, does not increase.
Both solvers converged at every step of every run.
The large maximum iteration counts of NCP-ADMM arise in rare steps with redundant contacts, where the contact forces are not unique and its linear convergence slows.

\bibliographystyle{SageH}
\bibliography{references}
\end{document}